\documentclass{article}
\usepackage{preamble}

\title{\texttt{lightRF}: Accelerating Random Forests with  Continuous Optimization}

\author{Shreyas Swaminathan\thanks{Email: \href{mailto:sks282@cornell.edu}{sks282@cornell.edu}}} 
\author{Sumanta Basu\thanks{Corresponding author: \href{mailto:sumbose@cornell.edu}{sumbose@cornell.edu}}}
\affil{Department of Statistics and Data Science, Cornell University}
\date{ }

\begin{document}

\maketitle

\begin{abstract}
%include  1 sentence answers to each of the bullet point questions.
Random forests (RF) are among the most popular off-the-shelf machine learning algorithms for tabular data, with wide applications in fields such as neuroscience and finance. However, they can be computationally expensive for massive datasets. 
Existing works such as \texttt{ranger} have improved the speed of RF by compactly representing the data, but its advantage remains somewhat limited to cases where the features have low cardinality. For RF with high cardinality and continuous features, the computational bottleneck remains an open problem.
Building on a premise that the split criterion for classification and regression trees (CART) can be approximated well by a smooth function for very large data sets, we propose \texttt{lightRF}, an algorithm that replaces the exhaustive search by a fast gradient descent optimization for large nodes.
Our core premise of local smoothness of CART split criterion in massive data enables integrating ideas from optimization literature into building fast RF and may be applicable to other tree ensembles such as gradient boosting.
We provide a statistical guarantee for an asymptotic version of our algorithm by observing that optimizing the CART split criterion is equivalent to estimating a single change point in mean using a cumulative sum (CUSUM) statistic. We show that the split fraction found by this search for a given node and feature is a consistent estimator of the true change fraction and that in large samples its normalized gain approaches that of exhaustive search used in CART. 
We compare \texttt{lightRF} against \texttt{ranger} and \texttt{randomForest} for classification and regression tasks on both synthetic and OpenML data sets, showing 45-82\% and 64-98\% reduction in runtime relative to \texttt{ranger} and \texttt{randomForest}, respectively, with broadly comparable aggregate predictive performance. 
Our implementation is open-sourced at \url{https://github.com/skswaminathan/lightRF/}.
\end{abstract}

% \newpage

\section{Introduction}\label{sec:intro}

% problem statement
Random forests are among the most popular and widely used methods for regression and classification tasks on tabular data \citep{breiman2001random}. 
% significance
Random forests have been applied to high-frequency trading \citep{mangat2022hft,sidogi2023signature},  volatility modeling \citep{luong2018forecasting,zeng2019online}, and prediction from electroencephalography (EEG), magnetoencephalography (MEG), and functional brain connectivity measurements \citep{engemann2022brainage,kamarajan2020eeg}. Despite having the highest prediction accuracy across many models, random forests can require substantially more fitting time on large, continuous predictor datasets as seen in instances of implied-volatility modeling \citep{zeng2019online} and EEG seizure detection \citep{carvajaldossman2025retraining}.

Their success in a variety of problem settings comes at a scaling computational cost. This is partly because at each internal node, the splitting criterion of classification and regression trees (CART) is evaluated at every candidate split of a feature to maximize impurity reduction: a search that is repeated over many features, for every node within each tree, and all trees in the forest. A faster split selection procedure would improve random forest scalability in these settings, allowing their predictive advantages to remain at lower costs on larger datasets.

For a node in a regression tree with data $(X_i, Y_i)_{i=1}^{n}$ ordered so that $X_1 \le \cdots \le X_n$, where $X_i$ denotes the value of a fixed candidate feature, the residual sum of squares (RSS) at a split threshold $c$ is
\[ \RSS(c) = \sum_{i:X_i \le c} \paren{Y_i - \widehat\mu_L(c)}^2 + \sum_{i:X_i > c} \paren{Y_i - \widehat\mu_R(c)}^2,\]
where \[ \widehat\mu_L(c) {}:= \frac{1}{N_L}\sum_{i:X_i \le c} Y_i \text{ and } \widehat\mu_R(c) {}:= \frac{1}{N_R}\sum_{i:X_i > c} Y_i \] are the mean responses in the left and right child nodes, respectively. Here $N_L$ and $N_R$ are the corresponding numbers of observations. The empirical regression CART gain at threshold $c$ is
\[ \widehat \Delta_{\mathrm{REG}}(c) := \sum_{i=1}^{n} \paren{Y_i - \overline Y}^2 - \RSS(c).\]
% Once we order the observations by $X_i$, any $c \in [X_k, X_{k+1})$ gives the same split after the $k$th observation, so we can write
Any $c \in [X_k, X_{k+1})$ gives the same split after the $k$th observation, so we can write
\[ \RSS(k) = \sum_{i=1}^{k} \paren{Y_i - \overline Y_{1:k}}^2 + \sum_{i=k+1}^{n} \paren{Y_i - \overline Y_{(k+1):n}}^2.\]
The empirical regression CART gain at this split is then
\[ \widehat \Delta_{\mathrm{REG}}(k) := \sum_{i=1}^{n} \paren{Y_i - \overline Y}^2 - \RSS(k).\]
For either representation of the split, we define the normalized RSS by
\begin{equation}\label{eq:empirical-normalized-rss}
    \widehat f_n(c) := \frac{\RSS(c)}{n} = \frac{\RSS(k)}{n} =: \widehat f_n(k)
    \qquad \text{for } X_k \le c < X_{k+1}.
\end{equation}
% For a minimum leaf size of $n_{\min}$, the admissible set $\mc K_n$ consists of the indices $k$ satisfying $n_{\min}\le k\le n-n_{\min}$ and $X_k<X_{k+1}$.
Let $\mc K_n$ denote the set of admissible split indices for the current feature. Since the parent sum of squares does not depend on $k$, \eqref{eq:empirical-normalized-rss} gives
\begin{equation}\label{eq:empirical-cart-split}
    \argmax_{k \in \mc K_n} \widehat \Delta_{\mathrm{REG}}(k) = \argmin_{k \in \mc K_n} \RSS(k) = \argmin_{k \in \mc K_n} \widehat f_n(k).
\end{equation}
The search is exhaustive in the sense that every single $k \in \mc K_n$ is evaluated to determine the maximizing split and is particularly expensive as $n$ (and hence $\abs{\mc K_n}$) scales.

% Therefore, we explore whether there exists an approximate, faster procedure that can replace the exhaustive CART split search altogether without substantially impacting the predictive behavior of the resulting random forest. 

% rigor of prior research 
Breiman's classical random forest algorithm, whose widely used \texttt{R} implementation is \texttt{randomForest} \citep{liaw2002randomforest}, relies on finding splits via exhaustive search over $k$. Modern implementations such as \texttt{ranger} reduce sorting and other overhead costs, but their exact split selection is still sensitive to the number of observations and \textit{cardinality} of features, i.e. the number of distinct values of the feature \citep{wright2017ranger}. For instance, if $X$ is ordinal with $5$ levels, it is enough to search over $4$ values of $k$. However, a continuous predictor with $1000$ distinct values within a node yields $999$ candidate thresholds, a quantity that can scale enormously with node size and number of candidate features (default $\sqrt{p}$ for classification and $p/3$ for regression). The \texttt{R} package \texttt{ranger} improves on \texttt{randomForest} through optimized \texttt{C++} data structures, memory management, and parallelization. Specifically, its frequency based preprocessing substantially reduces runtime for low-cardinality predictors, but doesn't have as strong an impact with continuous high-cardinality predictors; Wright and Ziegler empirically quantify this gap in a benchmark with 100,000 observations where \texttt{ranger} required 5.49 minutes for continuous predictors but only 0.69 minutes for dichotomous predictors \citep{wright2017ranger}. 
% Unlike GradTree which jointly optimizes all parameters of a decision tree using backpropagation and a straight-through operator \citep{marton2024gradtree}, \texttt{lightRF} retains the standard greedy CART structure and uses gradient information only to search for the split within the current node.  
\begin{figure*}[h]
    \centering
    \graphicspath{{paper/}}
    \includegraphics[width=\textwidth]{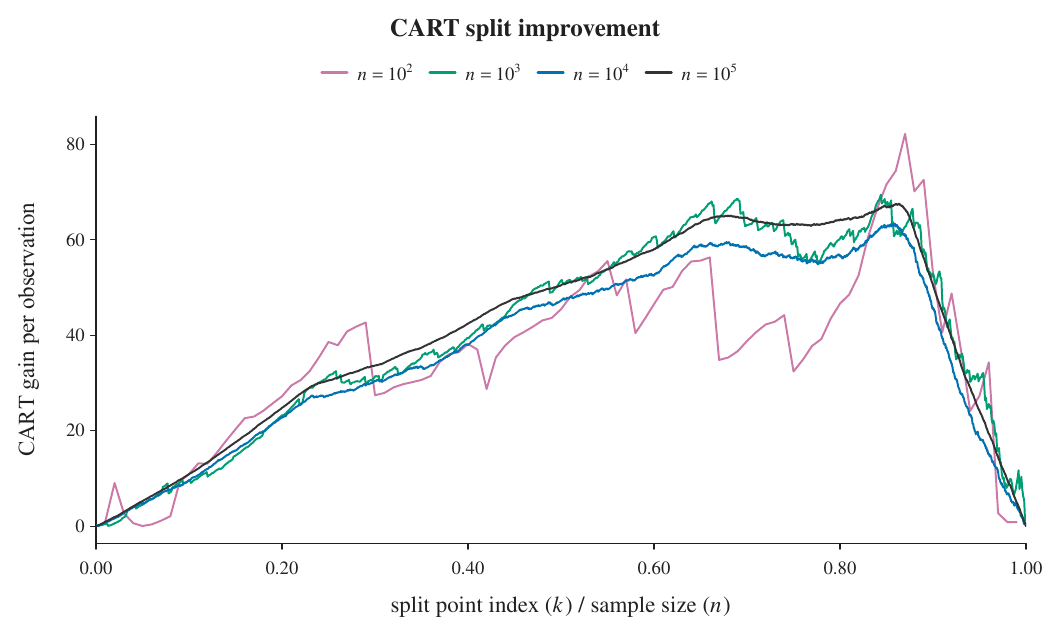}
    \caption{An example plot of CART split improvement on a dataset from \cref{sec:realdata} with a fixed feature and for nodes of size $n \in \set{10^2, 10^3, 10^4, 10^5}$. The plotted gain curve is noticeably smoother for larger $n$, which is what ultimately motivates us to consider a continuous optimization approach in lieu of standard exhaustive search. }
    \label{fig:cart-loss}
\end{figure*}

% \cref{fig:cart-loss} captures our \texttt{BNG(cpu\_act)} dataset from \cref{sec:realdata} with some fixed feature and compares the loss function when using a variety of $n$ values. The plotted loss function is noticeably smoother for larger $n$, which is what ultimately motivates us to consider a continuous optimization approach in lieu of standard brute force search. 

% scientific premise
In this paper, our core premise is that as $n$ becomes larger, the splitting criterion starts to resemble a smooth function of $k$ (see \cref{fig:cart-loss}). Therefore, it is reasonable to replace the exhaustive search by an optimization procedure for smooth functions, such as gradient descent or Newton-Raphson. To the best of our knowledge, this approach has not been explored in the literature.

% innovation 
% - (1) In finite samples, this is always a discrete optimization, and not amenable to GD calculation. However, for very large $n$, viewing the data as an i.i.d. sample from a bivariate distribution $(X, Y)$ allows us to estimate \textit{population} analogue of gradient, which can guide us to build a GD algorithm.
% - (2) Even then, one needs to ensure the GD formulae are analytically tractable and easy to compute. Plus, one needs to choose initialize and choose step size carefully.
% - (3) To understand the quality of approximation, and without any regularity on the level of smoothness of the loss function, known guarantees of GD are not applicable.

In finite samples, empirical CART gain is a step function of the split threshold, so finding the best split is a discrete optimization problem and is not amenable to a direct gradient calculation. However, for very large $n$, viewing the observations as independent and identically distributed (i.i.d.) draws from a bivariate distribution allows us to estimate the population gradient and use it to guide the search.
% Even then, we need to ensure the gradient formulae are analytically tractable and easy to compute.
Even then, the gradient formulae must be analytically tractable, and we need to estimate the gradient accurately enough to identify competitive splits and cheaply enough to preserve the savings from evaluating fewer candidates. Since $k$ indexes a split by rank, the gradient on this scale no longer involves the feature density $p_X(c)$, which is nontrivial to estimate both quickly and accurately. We also need to choose the initialization and step size carefully.
Finally, without assumptions on the smoothness of the loss function, known guarantees for gradient descent do not tell us how well this search approximates exhaustive CART or whether evaluating only a subset of admissible splits can consistently locate a single change point in mean.

% description of approach
In this paper, we introduce \texttt{lightRF}, a random forest variant written in \texttt{C++} with an \texttt{R} wrapper that formulates the CART split criterion as an optimization problem over ordered split indices.
% We derive the population analog (and its first order derivative) for the residual sum of squares (RSS) used in the impurity gain expression.
% We derive the population analog $f$ of the normalized RSS in \eqref{eq:empirical-normalized-rss} and its gradient $g$ on the split fraction scale.
We derive the population analog $f$ of the normalized RSS in \eqref{eq:empirical-normalized-rss} and its gradient $g$ with respect to the population split fraction.
% Then, we transform from the threshold space to the ordered index space.
After computing appropriate sample estimates for the terms in the gradient expression, we proceed from each random start via gradient descent in the ordered index space. Moreover, we provide hybrid support where smaller nodes are grown via exhaustive search rather than with gradient descent because it is comparatively inexpensive and avoids reliance on noisy small sample gradient estimates. In addition, we introduce hyperparameters relevant for gradient descent, including but not limited to step size, max iteration count, and the number of random starts; we also provide robust defaults for these terms. The inherent bootstrap, feature subsampling, recursive tree construction, and forest aggregation remain unchanged. We extend our derivations in the regression setting to binary classification because using RSS with binary labels finds the same splits as Gini impurity \citep[see][Theorem~1 in Section~2.3]{saha2023binary}. 

% results of validation (one paragraph each on theory, sim and realdata)
We provide theoretical justification for using optimization-based node splitting as an alternative to exhaustive CART split search. Our  analysis connects the proposed optimization setup to classical change point theory literature, motivated by the observation that reduction in RSS from a CART split is exactly the squared standardized cumulative sum (CUSUM) statistic \citep{bai1994}. Under a single change point in mean data generating process (DGP), we prove the fixed node consistency of the split found by an asymptotic version of \texttt{lightRF}'s gradient search under some regularity conditions.

In addition, we run experiments on synthetic data and real data. Our synthetic experiments include piecewise-constant and smooth regression functions, binary classification models, varying signal-to-noise ratios, sparse high-dimensional settings, and high-cardinality predictors. Our real data experiments include some regression and classification large-sample datasets obtained from OpenML. We compare \texttt{lightRF} to \texttt{randomForest} and \texttt{ranger} via $k$-fold cross-validation on a few metrics: fitting time, accuracy and area under the receiver operating characteristic curve (AUC) for classification, and relative mean squared error (ReMSE) for regression.
Across synthetic and OpenML datasets, \texttt{lightRF} substantially reduces fitting time relative to \texttt{randomForest}, with broadly comparable predictive performance (\cref{tab:synthetic-regression-rf,tab:synthetic-classification-rf,tab:openml-regression-randomforest,tab:openml-classification-rf}). Compared to \texttt{ranger}, our performance is more pronounced in the synthetic experiments and on OpenML datasets dominated by high-cardinality predictors (\cref{tab:synthetic-regression-ranger,tab:synthetic-classification-ranger,tab:openml-regression-ranger,tab:openml-classification-ranger}).

% summary of contributions: novelty
To our knowledge, \texttt{lightRF} is the first method to use an estimated population CART gradient to guide nodewise split search in a Breiman random forest. This lets us focus the search at each node on an adaptively chosen subset of candidate splits while retaining the usual CART criterion for selecting among them. For a fixed node and feature under a single change point in mean, we prove that an asymptotic version of this search consistently estimates the true change fraction and that the empirical normalized gain gap between our search and exhaustive CART vanishes in probability.

% The nontriviality of \texttt{lightRF} is threefold. First, although empirical CART gain appears locally smooth in large nodes (see \cref{fig:cart-loss}), it is a step function of the split threshold, making it unclear how to obtain an analytically tractable search direction. Second, the implementation must estimate that direction accurately enough to identify competitive splits and cheaply enough to preserve the savings from evaluating fewer candidates. Third, even for a single changepoint in mean DGP at a fixed node, the theory for exhaustive CART leaves open whether a search that evaluates only a subset of admissible splits can consistently locate the change and asymptotically match exhaustive CART. 

% outline of the rest of the paper
The rest of this paper is organized as follows. 
% \cref{sec:background} gives a brief review of historical and modern RF literature on this topic. 
% \cref{sec:background} introduces CART's loss function in the sample and population setting and studies its connection to theory in changepoint literature.
\cref{sec:method} introduces our relevant gradient derivations and our exact modifications to classical CART. \cref{sec:theory} covers a proof of consistency under a single change point in mean DGP. \cref{sec:simulation} and \cref{sec:realdata} benchmark \texttt{lightRF}'s performance against \texttt{randomForest} and \texttt{ranger} by metrics we discussed earlier. Our implementation is available at \url{https://github.com/skswaminathan/lightRF/}.

\paragraph{Notation.}
For a fixed node, we write $\P$ and $\mathbb{E}$ for probability and expectation conditional on membership in that node.
The notation $X_n\xto{\P} X$ denotes convergence in probability.
For random sequences, we write $X_n=O_\P(b_n)$ if $X_n/b_n$
is bounded in probability, and $X_n=o_\P(b_n)$ if
$X_n/b_n \xto{\P} 0$.
% Given observations $X_1,\ldots,X_n$, the notation $X_{(i)}$
% denotes the $i$th order statistic, so that
% $X_{(1)}\leq\cdots\leq X_{(n)}$.
For an event $E$, $\1{E}$ denotes its indicator, equal to $1$
when $E$ occurs and $0$ otherwise.
The notation $X_{1:n}$ denotes the sequence $X_1,\ldots,X_n$,
and $\overline X_{1:n}=n^{-1}\sum_{i=1}^{n}X_i$ denotes its mean.
The notation $[n]$ denotes the set $\set{1,2,\ldots,n}$.

% \input{02-background}
% \newpage

\section{Method}\label{sec:method}
In this section, we will introduce CART's population loss function and first order derivative. Furthermore, we will provide our first-order gradient search algorithm, introduce relevant hyperparameters, and extend the regression framework to binary classification. 

\subsection{\texttt{lightRF} split search}\label{subsec:gradRF_split_search}
Fix a node of size $n$ and candidate feature $j$ so that our (sorted) data $(X_i, Y_i)_{i=1}^{n}$ is bivariate. 
% To begin, we translate our empirical quantities from \cref{subsec:emp_cart_gain} to their corresponding population analogs.
% Let $\P$ denote the conditional distribution of $(X,Y)$ at the fixed node and $\mathbb{E}$ the corresponding expectation.
Prior theoretical work has studied the behavior of CART in the population setting \citep{klusowski2020sparse}. By \eqref{eq:empirical-normalized-rss}, a threshold $c$ and the corresponding split index $k$ give the same normalized loss $\widehat f_n(c)=\widehat f_n(k)$. For a candidate threshold $c$, 
\[ P_L(c) = \Pr{X \le c}, P_R(c) = \Pr{X > c}, \mu_L(c) = \E{Y \mid X \le c}, \text{ and }  \mu_R(c) = \E{Y \mid X > c}.\]
% It is implicit that all probabilities and expectations are with respect to the (conditional) distribution of observations at the fixed node.
Our population analog of the normalized loss $\widehat f_n$ in the threshold space is 
\begin{align}
    f(c) &= \E{(Y - \mu_L(c))^2 \1{X \le c}} + \E{(Y - \mu_R(c))^2 \1{X > c}} \notag \\ 
    % &= \E{Y^2 \1{X \le c}} - 2 \mu_L \E{Y \1{X \le c}} + \mu_L^2 \E{\1{X \le c}} 
    % + \E{Y^2 \1{X > c}} \notag  \\ 
    % &\hphantom{==} - 2 \mu_R \E{Y \1{X > c}} + \mu_R^2 \E{\1{X > c}} \notag \\ 
    % &= \E{Y^2} - 2 \mu_L \E{Y \1{X \le c}} + \mu_L^2 P_L(c) - 2 \mu_R \E{Y \1{X > c}} + \mu_R^2 P_R(c) \notag \\ 
    &= \E{Y^2} - \paren{\mu_L^2(c) P_L(c) + \mu_R^2(c) P_R(c)}. \label{eq:population-cart-cost}
\end{align}
% We can derive the normalized population CART equivalent of $\widehat G_n(t)$ in \eqref{eq:normalized-gain-cart} as
% \begin{align*}
%     G(c) &:= \E{(Y-\E{Y})^2}-\frac{1}{n}f_{\RSS}(c) \\
%     &=P_L(c)P_R(c)\paren{\mu_L(c)-\mu_R(c)}^2
% \end{align*}
% and conclude that
% \[ \argmax_c G(c)=\argmin_c f_{\RSS}(c) \]
% as well.
By \eqref{eq:population-cart-cost}, the population CART gain at threshold $c$ is
\begin{equation}
    G(c) := \E{\paren{Y-\E{Y}}^2}-f(c)=P_L(c)P_R(c)\paren{\mu_L(c)-\mu_R(c)}^2.
    \label{eq:population-cart-loss}
\end{equation}

\paragraph{Threshold-space and index-space gradients.} In order to do gradient descent, we must first compute the derivative of our normalized population loss from \eqref{eq:population-cart-cost}. For the following pointwise derivative calculations at a threshold $c$, under certain assumptions \footnote{we use $\mathbb{E}[Y^2]<\infty$, $0<P_L(c)<1$, $X$ has a density $p_X$ continuous at $c$, $x\mapsto\mathbb{E}[Y\mid X=x]$ has a version continuous at $c$, and $P_L'(c)=p_X(c)$} the tower property and fundamental theorem of calculus give

\begin{align}
    \frac{\di}{\di c} \E{Y \1{X \le c}} 
    = \frac{\di}{\di c} \E{\E{Y \1{X \le c} \mid X}} 
    &= \frac{\di}{\di c} \int \E{Y \1{X \le c} \mid X = x} p_X(x) \di x \notag \\
    % &= \frac{\di}{\di c} \int \1{x \le c} \E{Y  \mid X = x} p_X(x) \di x \\
    &= \frac{\di}{\di c} \int_{x \le c} \E{Y \mid X = x} p_X(x) \di x \notag \\
    &= p_X(c) \E{Y \mid X = c}. \label{eq:derivative_muL_PL}
\end{align}

Letting $\mu_c := \E{Y \mid X = c}$, we have 
\begin{align}
    f'(c) &= -\frac{\di}{\di c} \paren{ \mu_L^2 P_L + \mu_R^2 P_R} \notag \\
    &= -\frac{\di}{\di c} \paren{\frac{\E{Y \1{X \le c}}^2}{P_L(c)} + \frac{\paren{\E{Y} - \E{Y \1{X \le c}}}^2}{1 - P_L(c)}} \notag \\ 
    &= -p_X(c) \paren{ \frac{\E{Y \1{X \le c}} - \E{Y} P_L(c)}{P_L(c) (1 - P_L(c))}} \paren{2 \E{Y \mid X = c} - \set{ \mu_L + \mu_R }} \notag \\
     &= -\frac{p_X(c)(\mu_L - \E{Y}) (2\mu_c - \mu_L - \mu_R)}{1-P_L(c)} \notag \\ 
     &= -p_X(c)(\mu_L - \mu_R) (2\mu_c - \mu_L - \mu_R) \label{eq:gradient_threshold}.
\end{align}

Here, the dependence of $\mu_L$ and $\mu_R$ on the current threshold $c$ is implicit. Analyzing the equation $f'(c) = 0$ (via \eqref{eq:gradient_threshold}) to directly compute the threshold yields three cases.
\begin{enumerate}[label=(\roman*)]
    \item  If $\mu_L = \mu_R$, then $G(c)=0$ by \eqref{eq:population-cart-loss} so splitting at $c$ does not reduce the population loss.
    \item If $p_X(c) = 0$ and if $p_X(\cdot)$ is differentiable at interior points, nonnegativity of $p_X(\cdot)$ implies $p_X'(c) = 0$, and thus $f''(c) = 0$; this means that the second derivative test is inconclusive.
%     \item  If $2\mu_c - \mu_L - \mu_R = 0$, then it's not guaranteed by the second derivative test that we have a local minimum.
    \item  If $2\mu_c - \mu_L - \mu_R = 0$, then the second derivative test does not guarantee a local minimum at $c$.
\end{enumerate}
 The last two points, (ii) and (iii), are discussed in more detail in \cref{app:second-derivative}.
Hence, we stick to first-order gradient optimization methods and see that implementing gradient descent on the threshold scale requires us to have (sample) estimates for each term in \eqref{eq:gradient_threshold}. 
% Consequently, directly estimating this threshold-space derivative would require an empirical estimate of $p_X(c)$. In practice, we found this to be extremely nontrivial to estimate rapidly while maintaining accuracy. Motivated to find a route that avoids estimating $p_X(c)$ altogether, we discovered that this term disappears if we translate the gradient from the threshold space $c \in \R$ to the population split fraction $\tau$.
% In practice, we found it extremely nontrivial to estimate the feature density $p_X(c)$ both quickly and accurately.
In practice, it can be difficult to estimate the feature density $p_X(c)$ both quickly and accurately. However, we show next that this term disappears when we write the gradient in terms of the population split fraction $\tau$.

Recalling that $P_L$ is the cumulative distribution function of $X$, we know that for continuous $X$, $U := P_L(X) \sim \mathrm{Unif}(0,1)$. For a fixed $c$ and $\tau = P_L(c) \in (0,1)$, we see that 
\begin{equation}
    \set{X \le c} = \set{U \le \tau} \text{ almost surely} \label{eq:x_to_u_connection}
\end{equation}
% since $\set{X \le c} \subseteq \set{U \le u}$ by monotonicity and $\Pr{X \le c} = u = \Pr{U \le u}$. In the quantile space, if $\widetilde f_{\RSS}(u)$ denotes the population RSS split at $\set{U \le u}$, then \eqref{eq:x_to_u_connection} gives us
% \[ \widetilde f_{\RSS}(P_L(c)) = f_{\RSS}(c). \]
% Write $f_c$ for the population loss as a function of the threshold $c$ and $f_\tau$ for the same loss as a function of the split fraction $\tau$.
since $\set{X\le c}\subseteq\set{U\le\tau}$ by monotonicity (as $P_L$ is nondecreasing) and both events have probability $\tau$. With a slight abuse of notation, we write $f:\R\to\R$ for the population loss as a function of the threshold $c$ and $f:[0,1]\to\R$ for the same loss as a function of the split fraction $\tau=P_L(c)$. By \eqref{eq:x_to_u_connection} and the chain rule, wherever both derivatives exist we have
\begin{equation}
    f(c)=f(P_L(c)) \text{ and } f'(c)=p_X(c)f'(P_L(c)).
    \label{eq:threshold-rank-loss}
\end{equation}
% By \eqref{eq:gradient_threshold},
% \begin{align*}
%     \widetilde f_{\RSS}'(P_L(c)) &=-n p_U(P_L(c))\paren{\mu_L-\mu_R}\paren{2\mu_u-\mu_L-\mu_R} \\
%     &=-n\paren{\mu_L-\mu_R}\paren{2\mu_u-\mu_L-\mu_R}
% \end{align*}
% where
% \[ \mu_u=\E{Y\mid U=u}=\E{Y\mid P_L(X)=P_L(c)}, \]
% $p_U(\cdot) = 1$ is the probability density function of $U$, and $\mu_L, \mu_R, \mu_u$ above have implicit dependence on $u$. Letting $k \approx n P_L(c)$ and $f_{\RSS}(k) := \widetilde f_{\RSS}(k/n)$, by \eqref{eq:gradient-u-space} and chain-rule
% \begin{align}
%     f_{\RSS}'(k) &=\frac1n\widetilde f_{\RSS}'\paren{\frac{k}{n}} \notag \\
%     &=\frac1n\widetilde f_{\RSS}'\paren{P_L(c)} \notag \\
%     &=\frac1n\bracks{-n\paren{\mu_L-\mu_R}\paren{2\mu_u-\mu_L-\mu_R}} \notag \\
%     &=-(\mu_L-\mu_R)(2\mu_k-\mu_L-\mu_R), \label{eq:gradient-index}
% \end{align}
% where
% \[ \mu_k=\mu_u=\E{Y\mid X=P_L^{-1}(k/n)} \]
% and the dependence of $\mu_L$ and $\mu_R$ on the split index $k$ is now implicit.

% Writing $g(\tau)$ for the fraction-scale derivative $f_\tau'(\tau)$ in \eqref{eq:threshold-rank-loss}, we obtain
Let $\mu_\tau=\E{Y\mid U=\tau}$ and let $\mu_L,\mu_R$ denote the child means at this split. At fractions where the conditional mean is continuous, we can apply \eqref{eq:gradient_threshold} to $U$, whose density is 1. Writing $g(\tau)$ for the fraction-scale derivative $f'(\tau)$ in \eqref{eq:threshold-rank-loss}, we obtain
\begin{equation}
    g(\tau):= f'(\tau)=-(\mu_L-\mu_R)(2\mu_\tau-\mu_L-\mu_R).
    \label{eq:gradient-u-space}
\end{equation}
For an admissible split index $k \in [n]$, taking $\tau=k/n$ in \eqref{eq:gradient-u-space} gives
\begin{equation}
    g(k/n) = -(\mu_L-\mu_R)(2\mu_k-\mu_L-\mu_R),
    \label{eq:gradient-at-split}
\end{equation}
where $\mu_k := \E{Y\mid U=k/n} = \E{Y\mid X=P_L^{-1}(k/n)}$.

\paragraph{Empirical gradient search trajectory.}  We estimate each term in \eqref{eq:gradient-at-split} by
\begin{equation}
    \widehat \mu_L = \overline{Y}_{1:k}, \quad \widehat \mu_R = \overline{Y}_{(k+1):n}, \quad \text{and} \quad \widehat \mu_k = \frac{1}{b_k-a_k+1} \sum_{i=a_k}^{b_k} Y_i, \label{eq:gradient-term-estimators}
\end{equation}
where $a_k=\max\{1,k-h\}$, $b_k=\min\{n,k+h\}$, and the integer $h > 0$ in the $\widehat \mu_k$ expression is our local averaging bandwidth \footnote{Our initial approach to estimate $\mu_k$ was as follows: find the smallest $a \in [n]$ and largest $b \in [n]$ such that $X_a \ge c-h$ and $X_b \le c + h$ and then let $\widehat \mu_k = \frac{1}{b-a+1} \sum_{i=a}^{b} Y_i$. However, finding such an $a$ and $b$ takes logarithmic time asymptotically, whereas what we do in \eqref{eq:gradient-term-estimators} only takes constant time.}.
% Using \eqref{eq:gradient-term-estimators} to estimate terms in \eqref{eq:gradient-index} gives us the gradient estimator
Plugging \eqref{eq:gradient-term-estimators} into \eqref{eq:gradient-at-split} gives our estimator of $g(k/n)$, 
\begin{equation}
    \widehat g_{n}(k/n) = - (\widehat \mu_L - \widehat \mu_R)(2 \widehat \mu_k - \widehat \mu_L - \widehat \mu_R). \label{eq:gradient-estimate}
\end{equation}
In \cref{alg:gradrf-descent,alg:gradrf-node-split}, we write $\widehat g(k)$ for $\widehat g_n(k/n)$ in \eqref{eq:gradient-estimate} and $\widehat g_j(k)$ when the feature index $j$ is needed. For regression, we scale the estimated gradient as described in \cref{subsubsec:gradient-scaling-cache}. For an admissible split with $X_k \le c < X_{k+1}$, $\widehat g_n(c)$ and $\widehat g_n(k)$ denote this same fraction-scale gradient estimate.
% $\widehat g(k)$ denotes the estimated gradient used for descent, after appropriate scaling and caching described in \cref{subsec:impl_opt_and_hyper}.

At iteration $t$, we use the gradient descent update
\begin{equation}\label{eqn:GD}
    \widetilde k_t\gets\widetilde k_{t-1}-\eta_t\widehat g(k_{t-1}),
\end{equation}
where $\eta_t$ is the step size at iteration $t$.
% Since the algorithm is working in a \textit{discrete} index-space as opposed to continuous threshold space, we keep the proposed index $\widetilde k_t$ within the admissible range and project it onto the nearest admissible index to obtain $k_t$.
Gradient descent proposes an index $\widetilde k_t\in\R$. We keep this proposal within the admissible range and project it onto the nearest admissible index $k_t \in [n]$, which we use to evaluate the split. Since the algorithm is working in a \textit{discrete} index-space as opposed to standard continuous threshold space, we add some features for speedup and stability as described in \cref{subsubsec:projection-accumulation,subsubsec:gradient-scaling-cache}.

\subsubsection{Projection and step accumulation}\label{subsubsec:projection-accumulation}

For a fixed feature $j$, let $\mathcal K_n$ denote the set of admissible split indices
\[ \mathcal K_n := \set{k : n_{\min} \le k \le n - n_{\min},\ X_k<X_{k+1}} \]
where we leave its dependence on $j$ implicit and $n_{\min}$ is the minimum child size. 
% Here $X_k$ is the $k$th smallest value of feature $j$, and we leave this dependence on $j$ implicit in $\mathcal K_n$.
For nonempty $\mathcal K_n$, we define the projection operator $\Pi_{\mathcal K_n}(z)$ as the nearest admissible index, i.e. 
\[ \Pi_{\mathcal K_n}(z) = \min\argmin_{z' \in \mathcal K_n} |z-z'|.\]

We've tuned the step size to dynamically update and speed up convergence (see ``Step size'' in \cref{subsec:hyperparam}). For a node of size $n$, we start with initial step size $\eta_n$. The step size $\eta_t$ in \eqref{eqn:GD} is a function of $\eta_n$ that decreases with $t$ and shrinks further whenever the gradient changes sign. 
Splits are admissible only between distinct feature values, so tied values remain in the same child. When many observations share a feature value, consecutive indices in $\mathcal K_n$ can be far apart. A gradient step can land inside that gap and still project to the current index. Before the first gradient sign change, we therefore accumulate the same step until the projection changes or an endpoint is reached (\cref{line:accumulate-rank} of \cref{alg:gradrf-descent}).

For gradient search, $\mathcal K_n$ is represented implicitly. We first find the smallest and largest admissible split indices in the sorted feature values, avoiding a separate $O(n)$ scan to list them all. When a proposal falls inside a block of tied values, binary search finds the nearest index $k$ on each side of the proposal satisfying $X_k<X_{k+1}$ in $O(\log n)$ comparisons, and we project to the nearer admissible split. If two admissible indices are equally close to the proposed index, we choose the smaller one.
If several features tie for the best RSS, we keep the split from the one we sampled first (\cref{alg:gradrf-node-split}).

For example, with sorted feature values $X_{1:7}=(0,0,1,1,1,2,2)$ and $n_{\min}=2$, start the gradient search at $\widetilde k_0=k_0=2$ (i.e. $X_2=0$); in this example, $\mathcal K_n=\{2,5\}$ but we don't fully compute $\mc K_n$ a priori. A step of $+0.75$ proposes $2.75$. We first check $k=2$ on the left of $2.75$ and $k=3$ on the right. The split index $k=2$ is admissible since $X_2=0<X_3=1$. A split at $k=3$ would separate the tied values $X_3=X_4=1$, so we use binary search to find the first value strictly greater than $X_3$; this is $X_6=2$. Since $X_5=1<X_6=2$, the nearest admissible split index on the right is $k=5$. The proposed \mbox{$\widetilde k = 2.75$} projects back to $k=\Pi_{\mathcal K_n}(2.75)=2$. Accumulating the same step gives $3.5$, halfway between $2$ and $5$, so we break the projection tie by choosing the smaller index $k=\Pi_{\mathcal K_n}(3.5)=2$. One more step gives $\widetilde k_1=4.25$, which projects to $k_1=\Pi_{\mathcal K_n}(4.25)=5$. If the two splits have the same RSS, the gradient search keeps $2$ because it was scored first.

\subsubsection{Gradient scaling and caching}\label{subsubsec:gradient-scaling-cache}
For regression, the estimated gradient supplied to \textsc{GradPath} is normalized by the variance of the training responses to make it invariant to the response scale and allow for a common step size schedule across various datasets. If the training responses are constant, we skip normalization.
For each node-feature pair, we use a cache $\mathcal C$ to store the evaluated gradients at each visited index. This scales particularly well for multiple random starts or revisited indices because the estimate $\widehat g_j(\cdot)$ is independent of iteration count or the descent history. For example, if two starts visit $k=10$ for the same node and feature, we compute the gradient on the first visit and read it from $\mathcal C$ on the second.

Starting from $k_0$, \cref{alg:gradrf-descent} returns the final index of the gradient search trajectory.

\begin{algorithm}[H]
\normalsize
\caption{Gradient index-search trajectory (\textsc{GradPath})}
\label{alg:gradrf-descent}
\begin{algorithmic}[1]
\setlength{\itemsep}{2pt}
\algrenewcommand\algorithmicrequire{\textbf{Input:}}
\Require Node size $n$, start $k_0\in\mathcal K_n$, admissible indices $\mathcal K_n$, gradient estimate $\widehat g(\cdot)$, base step size $\eta_n$, iteration limit $T$, tolerance $\varepsilon$, shared node-feature cache $\mathcal C$
\State $\widetilde k_0\gets k_0$, $q\gets 0$ \Comment{$q$ counts gradient sign changes along this path}
\For{$t=1,\ldots,T$}
    \State Read $\widehat g(k_{t-1})$ from $\mathcal C$, computing and storing it if needed (\cref{subsubsec:gradient-scaling-cache}).
    \State \textbf{if} $\widehat g(k_{t-1})$ is nonfinite or $|\widehat g(k_{t-1})|\le\varepsilon$ \textbf{then return} $k_{t-1}$
    \State \textbf{if} $t>1$ and the gradient has changed sign since the previous iteration \textbf{then} $q\gets q+1$ \label{line:grad_flip}
    \State $\eta_t\gets\eta_n/(2^q\sqrt{t})$ (\cref{subsubsec:projection-accumulation}). \label{line:ss_shrink}
    \State Update $\widetilde k_t$ by \eqref{eqn:GD}. If it falls outside $[\min(\mathcal K_n),\max(\mathcal K_n)]$, use the nearer endpoint.
    \State $k_t\gets\Pi_{\mathcal K_n}(\widetilde k_t)$
    \State \textbf{if} $q=0$ and $k_t=k_{t-1}$ \textbf{then} accumulate the step and re-project (\cref{subsubsec:projection-accumulation}). \label{line:accumulate-rank}
    \State \textbf{if} $k_t=k_{t-1}$ \textbf{then return} $k_{t-1}$
\EndFor
\State \Return $k_{T}$
\end{algorithmic}
\end{algorithm}

% Previous version of Algorithm 1.
% \begin{algorithm}[H]
% \caption{Gradient index-search trajectory (\textsc{GradPath})}
% % \label{alg:gradrf-descent}
% \begin{algorithmic}[1]
% \algrenewcommand\algorithmicrequire{\textbf{Input:}}
% \Require node size $n$, initial $k_0\in\mathcal K$, nonempty admissible set $\mathcal K$ (implicit), estimated gradient $\widehat g(\cdot)$, base step size $\eta_n$, iteration limit $T_{\max}$, tolerance $\varepsilon$, node-feature gradient cache $\mathcal C$ shared across starts
% \State $(z,k,q,\widehat g_{\mathrm{prev}})\gets(k_0,k_0,0,0)$
% \For{$t=1,\ldots,T_{\max}$}
%     \If{$k\notin\mathcal C$}
%         \State $\mathcal C[k]\gets\widehat g(k)$
%     \EndIf
%     \State $\widehat g(k)\gets\mathcal C[k]$
%     \State \textbf{break if} $\widehat g(k)$ is nonfinite or $|\widehat g(k)|\leq\varepsilon$
%     \State $q\gets q+\1{\widehat g(k)\,\widehat g_{\mathrm{prev}}<0}$ % \label{line:grad_flip}
%     \State $\eta_t\gets\eta_n/(2^q\sqrt t)$ % \label{line:ss_shrink}
%     \State $z'\gets\operatorname{clip}(z-\eta_t\widehat g(k),\min\mathcal K,\max\mathcal K)$
%     \State $k'\gets\Pi_{\mathcal K}(z')$
%     \If{$k'=k$ and $q=0$}
%         \State Accumulate the same update $-\eta_t\widehat g(k)$ in $z'$ until its projection changes or a boundary is reached.
%         \State $k'\gets\Pi_{\mathcal K}(z')$
%     \EndIf
%     \State \textbf{break if} $k'=k$
%     \State $(z,k,\widehat g_{\mathrm{prev}})\gets(z',k',\widehat g(k))$
% \EndFor
% \State \Return $k$
% \end{algorithmic}
% \end{algorithm}

\subsection{Split selection in \texttt{lightRF}}\label{subsec:impl_opt_and_hyper}
The complete split search procedure in \cref{alg:gradrf-node-split} calls \textsc{GradPath} (\cref{alg:gradrf-descent}) from multiple random starts for each candidate feature and selects the best feature-index pair.

\subsubsection{Presorted feature orders and prefix sums}\label{subsubsec:presort-prefix-sums}
Before growing the forest, in \texttt{lightRF} we sort the observations once by each feature. \texttt{ranger} also sorts by feature when computing global ranks, and for classification \texttt{randomForest} scans presorted observations using cumulative class counts (regression still sorts at each node). We follow this precedent in \texttt{lightRF}; each child inherits the parent's ordering for each feature, so we can run the gradient search without sorting again at each node.

Sorting uses original row indices to break ties in feature values. In addition, we compute prefix sums in \cref{line:order-prefix-sums} of \cref{alg:gradrf-node-split} to compute the terms in \eqref{eq:gradient-term-estimators} in constant time. Computing the two child means from scratch would require summing all $n$ responses at each proposed split. The prefix sum $S_j:=\sum_{\ell=1}^j Y_\ell$ is the running total of the first $j$ responses in feature order. With $S_0=0$, the mean over indices $i+1,\ldots,j$ is $(S_j-S_i)/(j-i)$, so we need at most two lookups regardless of the interval length. For example, if $Y_{1:4}=(2,1,4,3)$, we obtain $S_{1:4}=(2,3,7,10)$ in one pass. At $k=2$, we get $\widehat\mu_L=(S_2-S_0)/2=3/2$ and $\widehat\mu_R=(S_4-S_2)/2=7/2$. With $h=1$, $\widehat\mu_k=(2+1+4)/3=(S_3-S_0)/3=7/3$.

\subsubsection{Other hyperparameters and random starts}\label{subsubsec:random-starts}
In \cref{alg:gradrf-node-split}, we see many other hyperparameters: $\eta_{n}$ is the base step size for our gradient descent, base local averaging bandwidth $h_{\mathrm{base}}$, maximum number of iterations $T$, number of random starts $R$, and an optional hybrid threshold $n_{\text{hybrid}}$. The cutoff $n_{\text{hybrid}}$ is an optional quantity (default 0) where nodes of size at most that cutoff use exhaustive search like CART and nodes larger than that size use our gradient method. In exhaustive search, we break RSS ties within a feature by choosing the smallest split index like \texttt{ranger} does for numeric predictors in regression. We quantify and motivate our explicit choices for these hyperparameters in \cref{subsec:hyperparam}.
For each feature, we divide the indices $k=n_{\min},\ldots,\max(\mathcal K_n)$ into $R$ consecutive groups of nearly equal size (one per index if there are fewer than $R$ indices). We draw one index uniformly from each group. If the draw would split a block of tied feature values, we use the last index of that block. We skip duplicate starts without redrawing, so we may run fewer than $R$ paths.

Our full gradient split search can be found in \cref{alg:gradrf-node-split} below. We keep notes light to aid interpretability. 

\begin{algorithm}[H]
\normalsize
\caption{Split selection in \texttt{lightRF}}
\label{alg:gradrf-node-split}
\begin{algorithmic}[1]
\setlength{\itemsep}{2pt}
\algrenewcommand\algorithmicrequire{\textbf{Input:}}
\Require Node $A$ data $(X_i,Y_i)_{i=1}^{n}$, $m_{\mathrm{try}}$, $n_{\min}$, $h_{\mathrm{base}}$, number of random starts $R$, $T$, $n_{\mathrm{hybrid}}$, $\varepsilon$
\State Sample $m_{\mathrm{try}}$ features $\mathcal M \subseteq [p]$ without replacement. Initialize the best split to \texttt{NULL} and its RSS to $\infty$.
\For{$j\in\mathcal M$}
    \State Read the observations in feature-$j$ order and compute the response prefix sums (\cref{subsubsec:presort-prefix-sums}). \label{line:order-prefix-sums}
    \State \textbf{continue if} the set $\mathcal K_n$ of admissible splits for feature $j$ is empty
    \If{$n\le n_{\mathrm{hybrid}}$}
        \State Set $k_j^\star$ to the smallest minimizer of $\RSS(k)$ over $\mathcal K_n$.
    \Else
        \State Draw up to $R$ random starts for feature $j$, sampling one index per group and keeping each resulting start once (\cref{subsubsec:random-starts,subsubsec:projection-accumulation}).
        \State Run \textsc{GradPath} (\cref{alg:gradrf-descent}) from each start, using $h_n$ and $\eta_n$ from \cref{subsec:hyperparam} and a shared cache $\mc C$ for $\widehat g_j$ (\cref{subsubsec:gradient-scaling-cache}).
        \State Score the cached indices in order of first visit, then any unscored endpoints in return order. Set $k_j^\star$ to the first index with finite RSS and update it only when RSS decreases by more than $\varepsilon$.
    \EndIf
    \State \textbf{if} a split was found and $\RSS(k_j^\star)$ is smaller than the best RSS so far, \textbf{then} store $(j,k_j^\star)$ and its RSS. 
\EndFor
\State \textbf{if} the best split is \texttt{NULL} \textbf{then return} \texttt{NULL}
\State Apply the best split, keep the parent's order for each feature in both children (\cref{subsubsec:presort-prefix-sums}), and \Return its feature-index pair.
\end{algorithmic}
\end{algorithm}

\subsection{Extending regression framework to binary classification}
Finally, we recognize that all derivations in \cref{subsec:gradRF_split_search} were explicitly for regression. For binary classification data, the standard Gini impurity-based classification loss function finds the exact same best split as RSS-based regression loss \citep[see][Theorem~1 in Section~2.3]{saha2023binary}. Saha and Datta state and prove this result, but for the sake of completeness, we formalize it in our notation.

\begin{proposition}[Equivalence of RSS and Gini splitting for binary labeled data]\label{prop:rss-gini-equiv}
For data $(X_i, Y_i)_{i=1}^{n}$ where $Y_i \in \set{0,1}$, we fix a node $A$ and feature $j$. For a candidate index $k$, we recall the Gini impurity gain for binary classification data 
\citep[see][p.~485, Eqs.~(2)--(3)]{strobl2007unbiased}
\[ \widehat \Delta_{\mathrm{CLS}}(k) := 2 \widehat p \paren{1 - \widehat p\,} - \frac{k}{n} \cdot 2 \widehat p_L \paren{1 - \widehat p_L} - \frac{n-k}{n} \cdot 2 \widehat p_R \paren{1 - \widehat p_R}\]
where $\widehat p, \widehat p_L, \widehat p_R$ denote the empirical proportion of data belonging to label 1 for the parent, left child, and right child nodes, respectively; $\widehat p_L$ and $\widehat p_R$ are explicitly dependent on $k$. 
We claim that 
\[ \argmax_{k}\widehat \Delta_{\mathrm{CLS}}(k) = \argmax_{k} \widehat \Delta_{\mathrm{REG}}(k).\]
Since our feature $j$ was fixed, this equality holds for all candidate feature and index-threshold pairs $(j,k)$ that belong to the candidate set.  
\end{proposition}
The proof can be found in \cref{app:rss-gini-equiv-proof}. 
This allows us to extend our analysis in \cref{sec:simulation,sec:realdata} to binary classification datasets. Unless specified otherwise, all references in this paper to ``classification" are limited to binary classification.

% \newpage
\section{Theoretical Guarantees}\label{sec:theory}

% talk about the theoretical results of the paper
In practice, we observe that \texttt{lightRF} has comparable accuracy to \texttt{ranger} and \texttt{randomForest}. In this section, we study split quality for a single change point in mean data generating process (DGP) by proving fixed-node consistency for \texttt{lightRF} (under the assumptions in \cref{subsec:theory-setup}) and a vanishing normalized loss gap between empirical CART and our proposed empirical gradient search. This theory is for an asymptotic version of our gradient search. Proofs of all propositions and lemmas in this section are deferred to \cref{app:consist-proof}. 

\subsection{CART gain and change point estimation}\label{subsec:cart-cusum}
At a fixed node, writing the population CART gain in \eqref{eq:population-cart-loss} in terms of the split fraction $\tau=P_L(c)$ gives
\begin{equation}\label{eq:population-gain-fraction}
    G(\tau) = \E{\paren{Y-\E{Y}}^2} - f(\tau)
    = \tau(1-\tau)\paren{\E{Y\mid X\le c}-\E{Y\mid X>c}}^2.
\end{equation}
Since the parent loss is constant across splits, maximizing $G(\tau)$ is equivalent to minimizing $f(\tau)$.

For a split after the $k$th observation in feature order, let $\tau=k/n$. The admissible split fractions are $\mc T_n:=\set{k/n:k\in\mc K_n}$. An ANOVA-like breakdown of the sum of squares gives the normalized empirical CART gain
\begin{equation}
        \widehat G_n(\tau) := \frac{1}{n}\widehat\Delta_{\mathrm{REG}}(k)
        = \frac{1}{n}\sum_{i=1}^n \paren{Y_i-\overline Y}^2-\widehat f_n(k) 
        = \tau(1-\tau)\paren{\overline Y_{1:k}-\overline Y_{(k+1):n}}^2. \label{eq:emp-cart-gain}
\end{equation}
The empirical gain $\widehat G_n(\tau)$ in \eqref{eq:emp-cart-gain} estimates $G(\tau)$ in \eqref{eq:population-gain-fraction}.
% At a fixed interior split fraction where the population child means differ, the unnormalized gain grows on the order of $n$. The $1/n$ scaling gives the gain per observation and leaves the maximizing split unchanged.
We can clearly see that the $1/n$ scaling doesn't depend on $k$ and hence has no effect on \eqref{eq:empirical-cart-split}. Its purpose is to keep the normalized gain bounded in probability since $\widehat \Delta_{\mathrm{REG}}(k) = O_\P(n)$ by \eqref{eq:emp-cart-gain}.

There is a direct connection between the regression CART split criterion and classical least squares change point estimation. For the CUSUM statistic $V_n(k):=\sqrt{k(n-k)/n}\,\abs{\overline Y_{1:k}-\overline Y_{(k+1):n}}$, \eqref{eq:emp-cart-gain} gives
\begin{equation}\label{eq:cusum-cart-gain}
    V_n(k)^2 = \frac{k(n-k)}{n}\paren{\overline Y_{1:k}-\overline Y_{(k+1):n}}^2
    = \widehat\Delta_{\mathrm{REG}}(k) = n\widehat G_n(k/n).
\end{equation}
Combining \eqref{eq:empirical-cart-split} and \eqref{eq:cusum-cart-gain} gives
\begin{equation}\label{eq:cusum-cart-split}
    \argmax_{k\in\mc K_n} V_n(k)^2
    = \argmin_{k\in\mc K_n} \RSS(k)
    = \argmax_{k\in\mc K_n} \widehat G_n(k/n).
\end{equation}
The first equality is explicit in \citet[p.~455]{bai1994}.
By \eqref{eq:cusum-cart-split}, exhaustive CART split search on sorted data is therefore equivalent to least squares estimation of the change point over the same admissible split indices.

This least squares formulation has been studied at least since \citet{hawkins1986simple}. More recently, \citet{kovacs2024optimistic} proposed an adaptive search that evaluates only a logarithmic number of candidates under certain change point structures. Here we use the estimated population CART gradient to select the splits to evaluate. Under a single change point in mean, we ask whether this subset of splits suffices to consistently locate the change point and asymptotically match the normalized gain of exhaustive CART.

\subsection{Setup}\label{subsec:theory-setup}
% Before relabeling, the node sample $(X_i, Y_i)_{i=1}^{n}$ is i.i.d with respect to the conditional law $P_A = P(\cdot \mid X \in A)$, where $A$ is fixed independent of the responses and $X_i$ denotes the value $(X_i)_j$, i.e. restricted to the candidate feature.
Fix a measurable node $A$ and a feature coordinate $j$. Before relabeling, the node sample $(X_i, Y_i)_{i=1}^{n}$ is i.i.d. under $\P$, where $A$ is fixed independent of the responses and $X_i$ denotes the value $(X_i)_j$, i.e. restricted to the candidate feature. For the rest of this section, we solely study the model with a single change point in mean, 
\[ Y_i = \mu_L \1{X_i \le c_{\star}} + \mu_R \1{X_i > c_{\star}} + \eps_i\]
for some $c_{\star} \in \R$, constants $\mu_L \neq \mu_R$, and noise $\eps$. 

% All probabilities and expectations in this section are under the conditional probability measure $P_A$ unless specified otherwise. Let $F_A$ denote the distribution function of $X$ under $P_A$ and let $\tau_{\star} := F_A(c_{\star})$.
Let $F$ denote the distribution function of $X$ under $\P$ and let $\tau_{\star} := F(c_{\star})$. For notational brevity, assume without loss of generality that the observations have been relabeled after sorting (as per \cref{line:order-prefix-sums} of \cref{alg:gradrf-node-split}, breaking ties by original observation index) so that $X_1 \le \cdots \le X_n$, with the responses and errors reordered accordingly. This convention applies throughout this section and its proofs. For some trimming constant $\alpha \in (0, 1/2)$, we let 
\[ \mc K_n := \set{k : \ceil{\alpha n} \le k \le \floor{(1-\alpha) n},\ X_k<X_{k+1}}  \text { and } \mc T_n := \set{k/n : k \in \mc K_n}\] 
denote the admissible index and fractional rank sets, respectively. We suppress the dependence on $n$ in the empirical means and returned split. For some fixed $\tau = k/n \in \mc T_n$, we define corresponding child means 
\[ \widehat \mu_L\paren{\tau} := \frac{1}{k} \sum_{i=1}^{k} Y_i \text{ and } \widehat \mu_R\paren{\tau} := \frac{1}{n-k} \sum_{i=k+1}^{n} Y_i.\]
% and corresponding normalized CART gain
% \[
%     \widehat G_n\paren{\tau} := \tau \paren{1 - \tau} \paren{\widehat \mu_L\paren{\tau} - \widehat \mu_R\paren{\tau}}^2 = \frac{1}{n} \widehat \Delta_{\mathrm{REG}}(k).
% \]
% The empirical gain $\widehat G_n(\tau)$ in \eqref{eq:normalized-gain-cart} estimates the population CART gain $G(\tau)$. For a threshold $c$ with $F_A(c)=\tau$, \eqref{eq:population-cart-loss} gives
% \[
%     G(\tau) := \E{\paren{Y-\E{Y}}^2} - f(\tau)
%     = \tau(1-\tau)\paren{\E{Y\mid X\le c}-\E{Y\mid X>c}}^2.
% \]
% Since the parent loss is constant across splits, maximizing $G(\tau)$ is equivalent to minimizing $f(\tau)$.
% \citet{bai1994} concludes that $n \widehat G_n\paren{\tau}$ is exactly the squared CUSUM statistic; hence, CART and squared CUSUM maximization select the same split.

For a gradient guided search, we let 
\[ W_n(k) := \set{i : \abs{i - k} \le h_n} \cap \set{1, \ldots, n} \text{ and } \widehat \mu_k\paren{\tau} := \frac{1}{|W_n(k)|} \sum_{i \in W_n(k)} Y_i \]
denote the local averaging interval and local average, respectively, with local averaging bandwidth $h_n$. Finally, we estimate the population gradient at the split fraction $\tau=k/n$ by 
\begin{equation}\label{eq:emp-grad-theory}
    \widehat g_n\paren{\tau} := -\paren{\widehat \mu_L\paren{\tau} - \widehat \mu_R\paren{\tau}} \paren{2 \widehat \mu_k\paren{\tau} - \widehat \mu_L\paren{\tau} - \widehat \mu_R\paren{\tau}}
\end{equation}
% as per \eqref{eq:gradient-index}. Since minimizing RSS is equivalent to maximizing the gain $G$, we define the population RSS gradient as $g\paren{\tau} := -G'\paren{\tau}$ for $\tau \neq \tau_{\star}$, so that the search follows the standard gradient-descent convention.
as in \eqref{eq:gradient-estimate}. Differentiating \eqref{eq:population-gain-fraction} on either side of $\tau_{\star}$ gives
\begin{equation}\label{eq:loss-gain-gradient}
    g(\tau) = f'(\tau) = -G'(\tau), \qquad \tau \neq \tau_{\star}.
\end{equation}

The following assumptions are made for the proof. 

\begin{assumption}[Interior change]\label{ass:int_boundary}
    The change fraction satisfies $\tau_{\star} \in (\alpha, 1-\alpha)$. $F$ is continuous on $\R$ and strictly increasing in a neighborhood of $c_{\star}$. 
\end{assumption}

\begin{assumption}[Error]\label{ass:error}
    Before relabeling, the errors $(\eps_i)_{i \ge 1}$ are i.i.d, independent of $(X_i)_{i \ge 1}$, centered, and have finite variance.
\end{assumption}

\begin{assumption}[Local averaging bandwidth]\label{ass:bandwidth}
    The integer bandwidth $h_n$ satisfies 
    \[ \frac{\sqrt{n}}{h_n} \to 0 \text{ and } \frac{h_n}{n} \to 0\]
    as $n \to \infty$, i.e. $\sqrt{n} \ll h_n \ll n$. 
\end{assumption}
Let $\Pi_{\mc T_n} : \R \to \mc T_n$ denote the projection from any point to the nearest valid split in fraction space (with deterministic tie breaking). In terms of the index projection from \cref{subsubsec:projection-accumulation}, $\Pi_{\mc T_n}(u)=\Pi_{\mc K_n}(nu)/n$. In addition, let 
\[ \rho_n := \sup_{u \in [\alpha, 1-\alpha]} \min_{v \in \mc T_n} \abs{u - v}\]
denote the covering radius of the discrete set of allowable split fractions inside $[\alpha, 1-\alpha]$. 

\begin{assumption}[Gradient search schedule]\label{ass:schedule}
    From some arbitrary starting point $\widehat \tau_0 \in \mc T_n$, the search follows
    \[ \widehat \tau_{t+1} = \Pi_{\mc T_n} \paren{\widehat \tau_t - \eta_n \widehat g_n\paren{\widehat \tau_t}} \qquad \text{ for } t = 0, \ldots, T_n - 1,\]
    for step size $\eta_n$ on the split-fraction scale and max iteration count $T_n$. As $n\to\infty$, we assume 
    \[ \eta_n \to 0, \quad \frac{\rho_n}{\eta_n} \to 0, \quad \text{ and } \quad T_n \eta_n \to \infty.\]
\end{assumption}

\begin{assumption}[Best visit retention]\label{ass:retention}
    The returned split is the best CART split visited by the gradient trajectory, 
    \[ \widehat \tau = \widehat \tau_{t^\star} \text{ where } t^\star = \argmax_{0 \le t \le T_n} \widehat G_n\paren{\widehat \tau_t}. \]
\end{assumption}

These assumptions provide sufficient conditions for analyzing our gradient-based search at a fixed node and feature; practical hyperparameter choices are discussed in \cref{subsec:hyperparam}. For \cref{ass:int_boundary}, the condition on $\tau_{\star}$ ensures the child nodes at $c_{\star}$ have positive probability and the condition on $F$ ensures that $c_{\star}$ is the unique $\tau_{\star}$-quantile. \cref{ass:error} preserves the i.i.d error structure after sorting and allows for Kolmogorov's inequality; the specific finite variance condition matches Bai's assumptions although his framework permits dependent linear process errors \citep{bai1994}. \cref{ass:bandwidth} reduces local noise, with $\sqrt n \ll h_n$ being imposed from our uniform error bound rather than being claimed as necessary. \cref{ass:schedule} follows traditional gradient descent, with the addition of a projection step since we're operating in the discrete index space; the rates ensure an adequate number of iterations to avoid premature termination, decaying step size to prevent overshooting, and rounding errors negligible relative to step size. Finally, \cref{ass:retention} retains the best visited split to allow consistency to follow from visiting a neighborhood of the true change point without requiring convergence of the final iteration. 

\subsection{Gradient Path}\label{subsec:grad_path}
% The proof of the main statement is organized as follows. First, CART/CUSUM criterion is uniformly separated around $\tau_{\star}$. Second, the population gain contains a single region whose derivative points towards $\tau_{\star}$. Third, the descent direction inherits this sign uniformly away from the change. Therefore, the search enters every fixed neighborhood of $\tau_{\star}$ and \cref{ass:retention} converts this path entry property into split consistency. 
First, we derive the population gain and compute its gradient under the single change point in mean model. We can use the sign of the gradient to identify the direction towards the true change fraction: a positive lower bound to argue the gradient cannot reverse direction away from $\tau_{\star}$ and a finite upper bound to control its magnitude. 
\begin{proposition}\label{prop:population_grad_deriv}
    Under the single change point in mean model and \cref{ass:int_boundary,ass:error}, the population counterpart of \eqref{eq:emp-cart-gain} is
    \begin{equation*}
    G\paren{\tau} = \begin{dcases}
    \paren{\mu_R - \mu_L}^2 \frac{\tau (1 - \tau_{\star})^2}{1-\tau} & \text{ for } \tau \le \tau_{\star} \\ 
    \paren{\mu_R - \mu_L}^2 \frac{(1-\tau) \tau_{\star}^2}{\tau} & \text{ for } \tau \ge \tau_{\star}. \\
\end{dcases}
\end{equation*}
    G is continuous and attains a unique maximum at $\tau_{\star}$. For $\tau \neq \tau_{\star}$, 
    \[ G'\paren{\tau}
    = 
    \begin{dcases}
        (\mu_R - \mu_L)^2 \frac{(1 - \tau_{\star})^2}{(1-\tau)^2} & \text{ for } \tau < \tau_{\star} \\ 
        - (\mu_R - \mu_L)^2 \frac{\tau_{\star}^2}{\tau^2} & \text{ for } \tau > \tau_{\star}.
    \end{dcases}\]
    Consequently, for every $\delta > 0$ satisfying $[\tau_{\star} - \delta, \tau_{\star} + \delta] \subset (\alpha, 1-\alpha)$, 
    \[ \inf_{\substack{ \tau \in [\alpha, 1-\alpha] \\ |\tau - \tau_{\star}| \ge \delta } } |G'\paren{\tau}| > 0 \quad \text{ and } \quad \sup_{\substack{ \tau \in [\alpha, 1-\alpha] \\ |\tau - \tau_{\star}| \ge \delta } } |G'\paren{\tau}| < \infty. \]
\end{proposition}
Second, we establish that empirical CART distinguishes splits in a $\delta$-neighborhood around $\tau_{\star}$ from those outside the neighborhood. 
\begin{proposition}[CART separation]\label{lma:cart_sep}
    Under \cref{ass:int_boundary,ass:error}, 
    \[ \max_{\tau \in \mc T_n} \abs{\widehat G_n\paren{\tau} - G\paren{\tau}} \xto{\P} 0.\]
    In addition, for every fixed $\delta > 0$ satisfying $[\tau_{\star} - \delta, \tau_{\star} + \delta] \subset (\alpha, 1-\alpha)$, there exists some $\widetilde \delta \in (0, \delta)$ such that 
    \[ \Pr{\min_{\substack{u \in \mc T_n \\ |u - \tau_{\star}| \le \widetilde \delta}} \widehat G_n\paren{u} > \max_{\substack{v \in \mc T_n \\ |v - \tau_{\star}| \ge \delta}} \widehat G_n\paren{v}} \longto 1.\]
\end{proposition}

% \begin{definition}
%     We call $\delta>0$ \emph{admissible} if $[\tau_{\star}-\delta,\tau_{\star}+\delta] \subset (\alpha,1-\alpha)$.
% \end{definition}
Third, we synthesize the population derivative from \cref{prop:population_grad_deriv} pointing towards $\tau_{\star}$ with the gradient estimator in \eqref{eq:emp-grad-theory}. Therefore, we show the descent direction $-\widehat g_n\paren{\tau}$ inherits the population gain gradient sign and that its magnitude is uniformly bounded above and away from zero outside the neighborhood of $\tau_{\star}$. 

\Needspace{3\baselineskip}
\begin{lemma}[Uniform consistency of gradient]\label{lma:grad_consistency}
    Under \cref{ass:int_boundary,ass:error,ass:bandwidth}, for every fixed $\delta > 0$ satisfying $[\tau_{\star} - \delta, \tau_{\star} + \delta] \subset (\alpha, 1-\alpha)$, 
    \[ \max_{\substack{\tau \in \mc T_n \\ \abs{\tau - \tau_{\star}} \ge \delta}} \abs{\widehat g_n\paren{\tau} - g\paren{\tau}} \xto{\P} 0.\]
    There are positive constants $c$ and $b$, which may depend on $\delta$ but are independent of $n$, such that, with probability tending to 1, $\widehat g_n\paren{\tau} \le -c$ for $\tau \le \tau_{\star} - \delta$, $\widehat g_n\paren{\tau} \ge c$ for $\tau \ge \tau_{\star} + \delta$, and $\abs{\widehat g_n\paren{\tau}} \le 2b$ uniformly outside this $\delta$-neighborhood of $\tau_{\star}$. 
\end{lemma}

Fourth, we combine the uniform consistency of our empirical gradient from \cref{lma:grad_consistency} with the search schedule to prove that our gradient search will enter any $\delta$-neighborhood of $\tau_{\star}$. 

\begin{proposition}[Path entry]\label{lma:path_entry}
    Under \cref{ass:schedule} and by \cref{lma:grad_consistency}, for every fixed $\delta > 0$ satisfying $[\tau_{\star} - \delta, \tau_{\star} + \delta] \subset (\alpha, 1-\alpha)$,
    \[ \Pr{\min_{0 \le t \le T_n} \abs{\widehat \tau_t - \tau_{\star}} \le \delta} \longto 1.\]
\end{proposition}

\subsection{Main result}
Piecing together our results from \cref{subsec:grad_path}, we show that our gradient search visits (in probability) any $\delta$-neighborhood of $\tau_{\star}$ in which empirical CART would prefer a split inside the neighborhood to any split outside of it. 
\begin{theorem}[Nodewise split consistency]\label{thm:main_consistency}
    Under \crefrange{ass:int_boundary}{ass:retention}, 
    \[ \widehat \tau \xto{\P} \tau_{\star}. \]
\end{theorem}

\begin{proof}
    Fix $\delta > 0$ satisfying $[\tau_{\star} - \delta, \tau_{\star} + \delta] \subset (\alpha, 1-\alpha)$. By \cref{lma:cart_sep}, we have some $\widetilde \delta \in (0,\delta)$ such that the event 
    \[ \mc H_1 := \set{\min_{\substack{u \in \mc T_n \\ |u - \tau_{\star}| \le \widetilde \delta}} \widehat G_n\paren{u} > \max_{\substack{v \in \mc T_n \\ |v - \tau_{\star}| \ge \delta}} \widehat G_n\paren{v}} \]
    has probability tending to 1. Moreover by \cref{lma:path_entry}, the event 
    \[ \mc H_2 := \set{\min_{0 \le t \le T_n} \abs{\widehat \tau_t - \tau_{\star}} \le \widetilde \delta}\]
    also has probability tending to 1. By construction, on $\mc H_2$ there exists some visited point $\widehat \tau_t$ for $0 \le t \le T_n$ satisfying $\abs{\widehat \tau_t - \tau_{\star}} \le \widetilde \delta$. Then by \cref{ass:retention}, 
    \[ \widehat G_n\paren{\widehat \tau} \ge \widehat G_n\paren{\widehat \tau_t} \] 
    for all $t = 0, \ldots, T_n$.
   On $\mc H_1$, $\widehat G_n\paren{\widehat \tau_t} > \widehat G_n\paren{v}$ for any $|v - \tau_{\star}| \ge \delta$. Combining the two statements means that $|\widehat \tau - \tau_{\star}| \ge \delta$ is impossible on $\mc H_1 \cap \mc H_2$. Thus, 
   \[ \Pr{\abs{\widehat \tau - \tau_{\star}} \ge \delta} \le \Pr{\mc H_1^c \cup \mc H_2^c} \le \Pr{\mc H_1^c} + \Pr{\mc H_2^c} \to 0.\]
   As $\delta > 0$ was arbitrary, we have $\widehat \tau \xto{\P} \tau_{\star}$ as required. 
\end{proof}

Finally, we translate the consistency result into a conclusion that, under the same assumptions, \texttt{lightRF} gradient search asymptotically reaches the same empirical split quality as CART.

\begin{corollary}\label{cor:cart_to_gradrf}
    Under the same conditions as \cref{thm:main_consistency}, 
    \[ \max_{\tau \in \mc T_n} \widehat G_n\paren{\tau} - \widehat G_n\paren{\widehat \tau} \xto{\P} 0.\]
\end{corollary}

\begin{proof}
    From \cite{bai1994}, we know $\argmax_{\tau \in \mc T_n} \widehat G_n\paren{\tau} \xto{\P} \tau_{\star}$ by consistency of CUSUM, and in \cref{thm:main_consistency} we show $\widehat \tau \xto{\P} \tau_{\star}$. A simple triangle inequality reveals the vanishing split-quantile gap between the splits found by CART and our gradient method, 
    \[ \abs{\argmax_{\tau \in \mc T_n} \widehat G_n\paren{\tau}  - \widehat \tau} \le \abs{\argmax_{\tau \in \mc T_n} \widehat G_n\paren{\tau}  - \tau_{\star}} + \abs{\widehat \tau - \tau_{\star}} \xto{\P} 0.\]
    Recall from \cref{prop:population_grad_deriv} that $G$ is continuous at $\tau_{\star}$, which means that $G\paren{\widehat \tau} \xto{\P} G(\tau_{\star})$ by the continuous mapping theorem. Hence, 
    \begin{align*}
        0 
        &\le 
        \max_{\tau \in \mc T_n} \widehat G_n\paren{\tau} - \widehat G_n\paren{\widehat \tau} \\ 
        &\le \max_{\tau \in \mc T_n} G\paren{\tau} + \max_{\tau \in \mc T_n} \abs{\widehat G_n\paren{\tau} - G\paren{\tau}} - \paren{G\paren{\widehat \tau} - \max_{\tau \in \mc T_n} \abs{\widehat G_n\paren{\tau} - G\paren{\tau}}} \\ 
        &\le G(\tau_{\star}) + \max_{\tau \in \mc T_n} \abs{\widehat G_n\paren{\tau} - G\paren{\tau}} - \paren{G\paren{\widehat \tau} - \max_{\tau \in \mc T_n} \abs{\widehat G_n\paren{\tau} - G\paren{\tau}}} \\ 
        &= G(\tau_{\star}) - G\paren{\widehat \tau} + 2 \max_{\tau \in \mc T_n} \abs{\widehat G_n\paren{\tau} - G\paren{\tau}} \xto{\P} 0 
    \end{align*}
    where the final line uses the continuity of $G$ and \cref{lma:cart_sep}. 
\end{proof}

% \newpage
\section{Numerical Experiments}\label{sec:simulation}

% premise of the experiment in simple English words, 2-3 sentences if possible
In this section, we consider 20 synthetic (10 regression and 10 classification) DGPs designed to evaluate fitting time and predictive performance across a variety of settings. These synthetic datasets allow us to compare methods under fixed conditions and study how the structure of our forest varies with respect to other standard implementations. The detailed descriptions of the individual DGPs are provided later in \cref{subsec:DGPs}.

% quantify performance metrics to formalize the previous paragraph
\subsection{Performance Metrics}\label{subsec:perf_metrics}
% As indicated earlier, we evaluate \texttt{lightRF} against \texttt{randomForest} and \texttt{ranger} in terms of both computational efficiency and predictive performance.
We evaluate \texttt{lightRF} against the standard \texttt{randomForest} implementation \citep{liaw2002randomforest} and the optimized \texttt{ranger} implementation \citep{wright2017ranger} in terms of fitting time and predictive performance. For ordered predictors, \texttt{ranger} sorts the distinct feature values once and uses their indices to aggregate counts and response summaries within each node. Low-cardinality predictors therefore yield few candidate split boundaries, whereas continuous predictors can still have a number of candidate splits proportional to the node size.

We measure computational efficiency by recording fitting time for each method and report the percentage reduction relative to each benchmark as $100\left(1-\frac{\text{\texttt{lightRF} fit time}}{\text{benchmark fit time}}\right)$. A positive sign ($+$) indicates a decrease in fitting time for \texttt{lightRF}; a negative sign ($-$) indicates an increase.
For regression, we compute the mean squared error (MSE) between the predictions and responses on each test fold and report relative MSE 
\[ \operatorname{ReMSE} = \frac{\operatorname{MSE}}{\operatorname{Var}\paren{Y_{\mathrm{test}}}}.\]
The denominator is the average squared deviation of the test responses from their fold mean. From a statistical perspective, $\operatorname{ReMSE} = 1 - R^2$ which makes the regression error comparable across datasets with differing $y$-scales. 

For classification, we report accuracy and AUC. Accuracy measures the overall classification performance and AUC measures how well the model separates positive and negative classes. 

All metrics above are evaluated using $k$-fold cross-validation (CV), where all three methods are evaluated on the same folds. We report the mean across five folds. Fitting time excludes fold construction and data preprocessing but includes package-specific overhead, so the reported reduction reflects the cost of training the package-specific forests themselves.

Because our objective is to obtain a meaningful reduction in fitting time with only a negligible loss in prediction accuracy, we deem that statistical tests on accuracy/AUC or MSE/ReMSE should be from the perspective of equivalence and not superiority. Therefore, we conduct paired two one-sided tests (TOST) using averaged values from the folds and giving each dataset equal weight, i.e. 
\begin{equation}\label{eq:tost}
    H_0 : |d| \ge \delta \quad \text{versus} \quad H_1 : |d| < \delta, 
\end{equation}
where $\delta$ is our chosen equivalence margin and $d$ is the aggregate measurement of interest (difference in means, mean log ReMSE ratio) across datasets. 
For classification, we test whether the difference in means between \texttt{lightRF} and one of $\set{\texttt{ranger}, \texttt{randomForest}}$ lies within 1 percentage point for accuracy and 0.01 for AUC. For regression, we analyze the log-ratio 
\[ 
% \log \paren{\frac{\overline{\operatorname{MSE}}_{\texttt{lightRF}}}{\overline{\operatorname{MSE}}_{\text{benchmark}}}} = 
\log \paren{\frac{\overline{\operatorname{ReMSE}}_{\texttt{lightRF}}}{\overline{\operatorname{ReMSE}}_{\text{benchmark}}}}
\]
for each dataset, where the bars represent arithmetic means over folds. We average these log-ratios across datasets and take $\delta = \log(1.05)$ which corresponds to a geometric mean ReMSE ratio lying within $[1/1.05, 1.05]$.

{%
\newcommand{\linkedcite}[2]{\href{#1}{\begin{NoHyper}\citealp{#2}\end{NoHyper}}}%
For the standard error calculation used in final pairwise comparisons, we compute within-dataset variability and covariance between methods evaluated on the same folds and use Welch--Satterthwaite effective degrees of freedom \citetext{\linkedcite{https://doi.org/10.2307/3002019}{satterthwaite1946}; \linkedcite{https://doi.org/10.1093/biomet/34.1-2.28}{welch1947}}. For regression, we use the delta method to approximate the variance of the log ratio of mean ReMSEs \citetext{\linkedcite{https://doi.org/10.1890/11-0423.1}{lajeunesse2011}}.} Since we're establishing separate equivalence claims of \texttt{lightRF} with \texttt{ranger} and \texttt{randomForest}, we apply the Holm-Bonferroni method to control family-wise error rate across the two comparisons within each metric. 
% Suppose the model and its benchmark(s) are trained on $m$ DGPs with $k$-fold CV. Although we have $mk$ total results to analyze, we cannot do a paired $t$-test because the comparisons aren't independent; different folds on the same dataset share a heavy overlap of training samples and so any analysis would artificially reduce the estimated standard error. As result, we average within each dataset and perform paired analysis at the $m$ dataset level, remarking that scaling $k$ wouldn't change this analysis beyond reducing variance in estimates. 
% We acknowledge that these tests have limited power, so we emphasize a holistic view of our other results alongside the TOST ones.  
These comparisons concern aggregate performance over the evaluated benchmark collection; the uncertainty estimates do not correct for dependence between CV folds, so we interpret the TOST results as approximate evidence of equivalence alongside our other results.

% add full experiment setup: DGP, tuning parameters, benchmark methods etc. so that the reader can reproduce it if needed
\subsection{DGPs}\label{subsec:DGPs}
At a high level, our DGPs target nonlinear interactions, correlated and high-dimensional predictors, label noise, and heavy tailed outcomes; most predictors are generated from continuous distributions to concretely address our hypothesis that \texttt{lightRF} will be faster than \texttt{ranger} in a setting where \texttt{ranger} doesn't benefit from reduced dataset size that would arise from binning during preprocessing. A couple of our DGPs are directly taken from existing RF literature, and many others are strongly motivated by prior work \citep{breiman2001random, strobl2008conditional, basu2018iterative, wang2023stability}. 

Let $\expit(z)=(1+\exp(-z))^{-1}$, let $p$ denote the number of features in the dataset, and let $i=1,\ldots,n$ index observations and $j=1,\ldots,p$ index features. Write $\mbf X_i=(X_{i1},\ldots,X_{ip})^\top$. 
Unless stated otherwise, assume predictors are mutually independent and all random draws are independent across observations. Categorical predictors are stored using integer level encodings.
% Datasets with prefix \texttt{reg} and \texttt{cls} refer to regression and binary classification, respectively. 

\bigskip
\noindent{\bfseries Regression DGPs}\par\medskip
\begin{enumerate}[series=dgps,widest=20,leftmargin=*]
  \renewcommand{\labelenumi}{%
    \textbf{\ifnum\value{enumi}<10 0\fi\arabic{enumi}.}%
  }

  \item \texttt{reg\_friedman1}: Combines nonlinear, quadratic, and linear effects as in \cite{friedman1991mars}
    \begin{itemize}[nosep, leftmargin=1.5em, label=$\circ$]
        \item $p = 10$, $X_{ij} \iid U(0,1)$, $\StdNormal{\eps_i}$
        \item Response \[Y_i = 10 \sin(\pi X_{i1} X_{i2}) + 20(X_{i3} - 0.5)^2 + 10 X_{i4} + 5X_{i5} + \eps_i \]
    \end{itemize}
    
  \item \texttt{reg\_sparse\_additive}: Sparse, smooth additive model 
    \begin{itemize}[nosep, leftmargin=1.5em, label=$\circ$]
        \item $p = 20$, $X_{ij} \iid U(0,1)$, $\Normal{\eps_i}{0}{0.5^2}$
        \item Response \[Y_i = 2 \sin(2 \pi X_{i1}) + 3(X_{i2} - 0.5)^2 + 1.5 \exp(X_{i3} - 0.5) + 2 \log(1+3X_{i4}) + \eps_i\]
    \end{itemize}
    
  \item \texttt{reg\_piecewise\_constant}: Axis-aligned, piecewise-constant response
  \begin{itemize}[nosep, leftmargin=1.5em, label=$\circ$]
        \item $p=12$, $X_{ij} \iid U(0,1)$, $\Normal{\eps_i}{0}{0.35^2}$
        \item Response 
        \begin{align*}
            Y_i &= 3 \1{X_{i1} > 0.6} - 2 \1{X_{i2} < 0.3} + 4 \1{X_{i3} > 0.5, X_{i4} < 0.4} \\
            &\hphantom{=} - 1.5\1{X_{i5} > 0.75} + 2 \1{X_{i6} < 0.2} + \eps_i
        \end{align*}
    \end{itemize}
    
  \item \texttt{reg\_oblique\_boundary}: Oblique decision boundaries not captured by a single axis-aligned split
  \begin{itemize}[nosep, leftmargin=1.5em, label=$\circ$]
        \item $p=15$, $X_{ij} \iid U(0,1)$, $\Normal{\eps_i}{0}{0.5^2}$
        \item Response \[ Y_i = 3 \1{X_{i1} + X_{i2} > 1} + 2 \1{X_{i3} - X_{i4} > 0} + 1.5 \max\paren{X_{i1} + X_{i3} - 1, 0} + \eps_i \]
    \end{itemize}

  \item \texttt{reg\_correlated\_signal}: Nonlinear signal with strongly correlated predictors
  \begin{itemize}[nosep, leftmargin=1.5em, label=$\circ$]
        \item $p=30$, $\Normal{\eps_i}{0}{0.75^2}$, $\mbf X_i \sim \mc N_{p}(0, \Sigma)$ where 
        \[
            \Sigma
            =
            \begin{pmatrix}
            \Sigma_5 & \mbf 0 & \cdots & \mbf 0 \\
            \mbf 0 & \Sigma_5 & \cdots & \mbf 0 \\
            \vdots & \vdots & \ddots & \vdots \\
            \mbf 0 & \mbf 0 & \cdots & \Sigma_5 \\
            \end{pmatrix}
            \qquad
            \text{ and }
            \qquad 
            \Sigma_5
            =
            \begin{pmatrix}
            1    & 0.85 & 0.85 & 0.85 & 0.85 \\
            0.85 & 1    & 0.85 & 0.85 & 0.85 \\
            0.85 & 0.85 & 1    & 0.85 & 0.85 \\
            0.85 & 0.85 & 0.85 & 1    & 0.85 \\
            0.85 & 0.85 & 0.85 & 0.85 & 1
            \end{pmatrix}
            \]
        \item Response 
        \[ Y_i = 2.5 \sin(X_{i1}) + 1.8X_{i2}^2 - 2.2 \1{X_{i5} > 0.2} + 1.2X_{i1} X_{i5} + \eps_i \]
    \end{itemize}
    
  \item \texttt{reg\_high\_dim\_sparse}: A high-dimensional sparse problem with 117/125 irrelevant predictors
      \begin{itemize}[nosep, leftmargin=1.5em, label=$\circ$]
            \item $p = 125$, $X_{ij} \iid \mc N(0,1)$, $\StdNormal{\eps_i}$
            \item Response 
            \begin{align*}
                Y_i &= 1.8X_{i1} - 1.5X_{i2}^2 + 2.2\sin(X_{i3}) + 1.3 X_{i4} X_{i5} - 1.4 \1{X_{i6} > 0} \\
                &\hphantom{=} + 0.8 \abs{X_{i7}} + 1.1 \expit(X_{i8}) + \eps_i
            \end{align*}
        \end{itemize}
        
  \item \texttt{reg\_heteroskedastic}: Nonlinear mean function with predictor-dependent noise
    \begin{itemize}[nosep, leftmargin=1.5em, label=$\circ$]
        \item $p = 20$, $X_{ij} \iid U(0,1)$, $\eps_i \mid \mbf X_i \sim \mc N(0, (0.2 + 2X_{i5})^2)$.
        \item Response 
        \[ Y_i = 2 \sin (2 \pi X_{i1}) + 2.5 X_{i2} + 3(X_{i3} - 0.5)^2 - 1.5 \1{X_{i4} > 0.7} + \eps_i \]
    \end{itemize}
    
  \item \texttt{reg\_heavy\_tailed}: Friedman-esque nonlinear signal with heavy tail errors
    \begin{itemize}[nosep, leftmargin=1.5em, label=$\circ$]
        \item $p = 15$, $X_{ij} \iid U(0,1)$, $\eps_i \iid t_3$ (standard Student's $t$-distribution with 3 degrees of freedom)
        \item Response 
        \[ Y_i = 6\sin (\pi X_{i1} X_{i2}) + 4(X_{i3} - 0.5)^2 + 3X_{i4} - 2X_{i5} + \eps_i\]
    \end{itemize}
    
  \item \texttt{reg\_categorical\_main\_effects}: Numerical and categorical main effects
    \begin{itemize}[nosep, leftmargin=1.5em, label=$\circ$]
        \item $p = 10$ (6 continuous and 4 categorical), $X_{ij} \iid U(0,1)$ for $1 \le j \le 6$, $\Normal{\eps_i}{0}{0.7^2}$, and one category chosen uniformly at random for each categorical feature from a set of categories:
        \[
            A_i \iid \mathrm{Unif}\set{\mathrm{A}_1,\ldots,\mathrm{A}_5}; \quad
            B_i \iid \mathrm{Unif}\set{\mathrm{B}_1,\ldots,\mathrm{B}_6}; \quad
            C_i \iid \mathrm{Unif}\set{\mathrm{C}_1,\ldots,\mathrm{C}_8}; \quad
            D_i \iid \mathrm{Unif}\set{\mathrm{D}_1,\ldots,\mathrm{D}_{10}}
        \]
        \item Response 
        \begin{align*}
            Y_i 
            &= 2X_{i1} - 1.5 \1{X_{i2} > 0.4} + 1.2 \sin(2 \pi X_{i3}) + \paren{\begin{dcases}
            2 & \text{ if } A_i \in \set{\mathrm{A}_2, \mathrm{A}_5} \\ 
            -0.5 & \text{ otherwise}
            \end{dcases} } \\
            &\hphantom{=} +
            \paren{\begin{dcases}
                -1.7 & \text{ if } C_i \in \set{\mathrm{C}_3, \mathrm{C}_4, \mathrm{C}_7} \\ 
                0.4 & \text{ otherwise }
            \end{dcases}}
            + \eps_i
        \end{align*}
    \end{itemize}
    
  \item \texttt{reg\_grouped\_categorical}: High-cardinality categorical predictor belonging to several response groups
    \begin{itemize}[nosep, leftmargin=1.5em, label=$\circ$]
        \item $p = 8$ (7 continuous and 1 categorical), $X_{ij} \iid U(0,1)$ for continuous, $\Normal{\eps_i}{0}{0.7^2}$, and $g_i$th category chosen uniformly at random from 50 total: 
        \[ L_{g_i} \sim \mathrm{Unif}\set{\mathrm{L}_1, \ldots, \mathrm{L}_{50}} \]
        \item Response 
        \[ Y_i = 2.5 \1{g_i \le 8} - 1.8 \1{21 \le g_i \le 32} + 1.2 \1{g_i \equiv 0 \hskip 5pt (\bmod{7})} + 2 X_{i1} - 1.4 X_{i2}^2 + \eps_i \]
    \end{itemize}
    
\end{enumerate}

\bigskip
\noindent{\bfseries Classification DGPs}\par\medskip

Let $\Bern(a)$ refer to the Bernoulli distribution with parameter $a$ and let $\oplus$ denote XOR.

\begin{enumerate}[resume=dgps, widest=20, leftmargin=*]
  \renewcommand{\labelenumi}{%
    \textbf{\ifnum\value{enumi}<10 0\fi\arabic{enumi}.}%
  }
  
  \item \texttt{cls\_logistic\_additive}: Probabilistic problem with smooth, quadratic, linear, and threshold effects
    \begin{itemize}[nosep, leftmargin=1.5em, label=$\circ$]
        \item $p=20$, $X_{ij} \iid U(0,1)$
        \item Response 
        \[ Y_i \mid \mbf X_i \sim \Bern\paren{\expit \bracks{2 \sin (2 \pi X_{i1}) + 2X_{i2} - 3(X_{i3} - 0.5)^2 + 1.5 \1{X_{i4} > 0.6} - X_{i5} }}\]
    \end{itemize}
    
  \item \texttt{cls\_friedman\_binary}: Binary classification adaptation of \texttt{reg\_friedman1}
    \begin{itemize}[nosep, leftmargin=1.5em, label=$\circ$]
        \item $p = 10$, $X_{ij} \iid U(0,1)$, define 
        \[ f_i = 10 \sin(\pi X_{i1} X_{i2}) + 20 (X_{i3} - 0.5)^2 + 10 X_{i4} + 5 X_{i5}\]
        \item Response 
        \[ Y_i \mid \mbf X_{1:n} \sim \Bern\paren{\expit \bracks{ 1.25 \times \frac{f_i - \frac{1}{n} \sum_{j=1}^{n} f_j}{\sqrt{ \frac{1}{n-1} \sum_{k=1}^{n} \paren{f_k - \paren{\frac{1}{n} \sum_{j=1}^{n} f_j}}^2}}}}\]
    \end{itemize}
    
  \item \texttt{cls\_xor\_parity}: Standard, pure XOR interaction 
    \begin{itemize}[nosep, leftmargin=1.5em, label=$\circ$]
        \item $p = 10$, $X_{ij} \iid U(0,1)$
        \item Response 
        \[ Y_i \mid \mbf X_i \sim \Bern\paren{0.05 + 0.90 \bracks{\1{X_{i1} > 0.5} \oplus \1{X_{i2} > 0.5}}}\]
    \end{itemize}
    
  \item \texttt{cls\_checkerboard}: Alternating classes in $4\times 4$ checkerboard pattern
    \begin{itemize}[nosep, leftmargin=1.5em, label=$\circ$]
        \item $p = 12$, $X_{ij} \iid U(0,1)$
        \item Response 
        \[ Y_i \mid \mbf X_i \sim \Bern\paren{0.08 + 0.84 \1{\floor{4 X_{i1}} + \floor{4 X_{i2}} \equiv 0 \hskip 5pt (\bmod{2})}}\]
    \end{itemize}
    
  \item \texttt{cls\_rare\_positive}: Imbalanced class structure with rare positive outcomes
    \begin{itemize}[nosep, leftmargin=1.5em, label=$\circ$]
        \item $p = 25$, $X_{ij} \iid \mc N(0,1)$
        \item Response 
        \begin{align*}
           Y_i \mid \mbf X_i &\sim \Bern\left(\expit \left[-3.1 + 1.4 X_{i1} - 1.1 |X_{i2}| +  1.2 \sin(X_{i3}) \right. \right. \\
           &\hphantom{===} \left. \left. + \1{X_{i4} X_{i5} > 0.5} + 0.8 \1{X_{i6} > 1}\right]\right)  
        \end{align*}
    \end{itemize}
    
  \item \texttt{cls\_correlated\_redundant}: Nonlinear setting with strongly correlated predictors
    \begin{itemize}[nosep, leftmargin=1.5em, label=$\circ$]
        \item $p = 40$, $\mbf X_i \sim \mc N_p(0, \Sigma)$ where 
        \[
        \Sigma
        =
        \begin{pmatrix}
        \Sigma_5  & \mbf 0 & \cdots & \mbf 0\\
        \mbf 0 & \Sigma_5  & \cdots & \mbf 0 \\
        \vdots     & \vdots     & \ddots & \vdots     \\
        \mbf 0 & \mbf 0 & \cdots & \Sigma_5
        \end{pmatrix}
        \qquad
        \text{and} 
        \qquad 
        \Sigma_5
        =
        \begin{pmatrix}
        1    & 0.85 & 0.85 & 0.85 & 0.85 \\
        0.85 & 1    & 0.85 & 0.85 & 0.85 \\
        0.85 & 0.85 & 1    & 0.85 & 0.85 \\
        0.85 & 0.85 & 0.85 & 1    & 0.85 \\
        0.85 & 0.85 & 0.85 & 0.85 & 1
        \end{pmatrix}
        \]
        \item Response 
        \[ Y_i \mid \mbf X_i \sim \Bern\paren{\expit\bracks{1.6 X_{i1} - 1.3 X_{i2}^2 + 1.5 X_{i3} X_{i4} + 0.9 \1{X_{i5} > 0}}}\]
    \end{itemize}
    
  \item \texttt{cls\_noisy\_labels}: Robustness to symmetric class conditional training label contamination
    \begin{itemize}[nosep, leftmargin=1.5em, label=$\circ$]
        \item $p = 20$, $X_{ij} \iid U(0,1)$ 
        \item Clean response 
        \[ Y_i^{\mathrm{clean}} \mid \mbf X_i \sim \Bern\paren{\expit\bracks{2.5 \sin(2 \pi X_{i1}) + 2 X_{i2} - 2.5 X_{i3} X_{i4} + 1.5 \1{X_{i5} > 0.6}}}\]
        \item Test response is same as the clean response; training (contaminated) response is 
        \[ Y_i^{\mathrm{train}} = Y_i^{\mathrm{clean}} \oplus B_i \text{ where } B_i \iid \Bern(0.2) \text{ for } 1 \le i \le n_{\mathrm{train}}\]
        so the XOR flips each training label (class conditional noise) with probability 0.2. 
    \end{itemize}
    
  \item \texttt{cls\_categorical\_interaction}: Categorical, numerical, threshold, and linear effects
    \begin{itemize}[nosep, leftmargin=1.5em, label=$\circ$]
        \item $p = 8$ (5 continuous and 3 categorical), $X_{ij} \iid U(0,1)$ for $1 \le j \le 5$, and one category chosen uniformly at random for each categorical feature from a set of categories: 
        \[
            A_i \iid \mathrm{Unif}\set{\mathrm{A}_1,\ldots,\mathrm{A}_4}; \quad
            B_i \iid \mathrm{Unif}\set{\mathrm{B}_1,\ldots,\mathrm{B}_5}; \quad
            C_i \iid \mathrm{Unif}\set{\mathrm{C}_1,\ldots,\mathrm{C}_6}
        \]
        \item Response 
        \begin{align*}
             Y_i \mid \mbf X_i &\sim \Bern\left(\expit \left[ -0.5 + 2.2 \1{A_i \in \set{\mathrm{A}_2,\mathrm{A}_4}}\1{B_i = \mathrm{B}_3}  \right. \right. \\
             &\hphantom{===} \left. \left. + 1.4 \1{C_i \in \set{\mathrm{C}_1,\mathrm{C}_6}} + 1.6 \1{X_{i1} > 0.55} - 1.2 X_{i2} + X_{i3} X_{i4} \right] \right)
        \end{align*}
    \end{itemize}
    
  \item \texttt{cls\_high\_dim\_sparse}: A high-dimensional sparse problem with 115/125 irrelevant predictors
    \begin{itemize}[nosep, leftmargin=1.5em, label=$\circ$]
        \item $p = 125$, $X_{ij} \iid \mc N(0,1)$
        \item Response 
        \begin{align*}
            Y_i \mid \mbf X_i &\sim \Bern\left(\expit\left[1.2 X_{i1} - 1.3 X_{i2}^2 + \sin(X_{i3}) + 1.1 X_{i4} X_{i5} - 0.9 \1{X_{i6} > 0.5} \right. \right. \\ 
            &\hphantom{===} \left. \left. + 0.7 |X_{i7}| - 0.8 X_{i8} + 0.6 \expit(X_{i9}) + 0.7 \1{X_{i,10} < -0.5}\right]\right)
        \end{align*}
    \end{itemize}
    
  \item \texttt{cls\_radial\_boundary}: Probabilistic circular boundary separating inner and outer region
    \begin{itemize}[nosep, leftmargin=1.5em, label=$\circ$]
        \item $p = 20$, $X_{ij} \iid \mc N(0,1)$
        \item Response 
        \[ Y_i \mid \mbf X_i \sim \Bern\paren{\expit\bracks{3(X_{i1}^2 + X_{i2}^2 - 1.6)}}\]
    \end{itemize}
    
\end{enumerate}

\subsection{Hyperparameters}\label{subsec:hyperparam}
We quantify and motivate our hyperparameters used in \cref{alg:gradrf-node-split}. The quantity $n_{\min}$ in \cref{alg:gradrf-node-split} denotes the minimum size required for leaves; we follow standard practice in RF literature by setting this value equal to 5 for regression and 1 for classification. Similarly, we set $m_{\text{try}}$ to equal $\floor{\sqrt p}$ for classification and $\max\set{1,\floor{p/3}}$ for regression.

\subsubsection*{Random starts and hybrid cutoff}
Tuning over a range of candidates, we found that $R = 5$ random starts alongside $T = 40$ max iterations noticeably reduced fitting time while finding good split points.

In addition, we support a hybrid version of \texttt{lightRF}, where splits for node sizes less than or equal to some value $n_{\mathrm{hybrid}}$  are computed exhaustively as \texttt{randomForest} or \texttt{ranger} does. Our default in the code is set to 0 which means gradient descent runs at every node; however, we strongly recommend using the hybrid version and setting $n_{\text{hybrid}} \approx R T$ for the best performance because exhaustive search whose computation cost is linear in node size becomes smaller than $RT$, which is an upper bound on the number of gradient calculations our descent entails. In our results provided in \cref{subsec:synth_res,sec:realdata}, we set $n_{\mathrm{hybrid}} = 250$. 

\subsubsection*{Step size}
Although it may seem like $T = 40$ is not enough iterations to find local minima of RSS expression, we've tuned the step size to dynamically update and speed up convergence. For a node of size $n$, we initialize the learning rate/step size as 
\[ \eta_n = \max\set{1, \sqrt{n}, \frac{n}{100}}.\]
The 1 is to prevent vanishing learning rates in very small nodes, the $n/100$ allows the search to traverse over a meaningful fraction of indices at large nodes in limited iterations, and finally, the $\sqrt n$ boosts the learning rate in small to medium nodes because we found $n/100$ to be too small which led to the descent terminating prematurely. In addition, as seen in \cref{line:grad_flip,line:ss_shrink} of \cref{alg:gradrf-descent}, at timestep $t$ we update the step size 
\[ \eta_t = \frac{\eta_n}{2^q \sqrt{t}} \text{ where } q = \text{number of times gradient direction flipped in consecutive iterations}. \]
The $\sqrt{t}$ refines the step size to allow smaller jumps, and the motivation behind $q$ is that two consecutive visited points with differing gradient signs may contain a local minimum and so we further shrink our step size to ensure this basin is explored. 

\subsubsection*{Local averaging bandwidth}
We set our baseline local averaging bandwidth to $h_{\mathrm{base}} = 25$ and for a node of size $n$ we compute its bandwidth $h_n$ as 
\[  h_n = \max\set{1, \min\paren{\floor{\frac{n-1}{4}}, \max\set{h_{\mathrm{base}}, \floor{\frac{\sqrt n}{2}}}}}. \] 
Our construction for $h_n$ reflects a finite sample heuristic of \cref{ass:bandwidth}; the base value of 25 was held fixed across all experiments and not tuned separately by dataset. Although the theory in \cref{sec:theory} required $\sqrt n / h_n \to 0$ which is not satisfied in this case, in practice using $\floor{\frac{\sqrt n}{2}}$ for large nodes behaves very reasonably. It behaves similarly to if we normalized $n^{2/3}$ (which satisfies \cref{ass:bandwidth}) by some larger constant. In general, our practical heuristics, which do not satisfy all the assumptions in \cref{sec:theory} for asymptotic analysis, nevertheless display comparable predictive performance as seen in \cref{subsec:synth_res,sec:realdata}.

% walk through the findings: figures and tables
\subsection{Results}\label{subsec:synth_res}
In this subsection and \cref{sec:realdata}, fit time, accuracy, AUC, and ReMSE are reported as 5-fold means unless stated otherwise. Fitting times are displayed in seconds (s), rounded to the nearest second. Percentage reductions in fitting time are calculated from the unrounded times. For classification, each $\Delta$ is $100\times(\texttt{lightRF}-\text{benchmark})$ in percentage points; positive differences favor \texttt{lightRF}. For regression, each ratio is \texttt{lightRF} / benchmark; ratios below 1 favor \texttt{lightRF} and above 1 favor the benchmark.

The following results are for the 20 DGPs from \cref{subsec:DGPs} with $n = 10^5$ data points and 1000 trees using 5-fold CV. Although \texttt{lightRF} supports multithreading like \texttt{ranger}, we run both with one thread for an equal comparison to \texttt{randomForest}. All three methods were run with \texttt{-O2}
compiler optimization. 

\subsubsection*{Regression and Classification Tables}

{\small
\noindent Fit time, accuracy, AUC, and ReMSE are reported as five-fold means.
The results cover the 20 DGPs with \(n=10^5\) data points and
\(1{,}000\) trees using five-fold CV, with \(1{,}000\) held-out
evaluation rows per fold. Fit time is seconds per forest. The \texttt{lightRF} and \texttt{ranger} fits use
one thread and disable out-of-bag (OOB) diagnostics; \texttt{randomForest} includes
OOB diagnostics.
Reduction (\%) is $100\left(1-\frac{\text{\texttt{lightRF} fit time}}{\text{benchmark fit time}}\right)$, calculated from unrounded fitting times.
For classification, each difference is \(100\) times
(\texttt{lightRF} minus benchmark) in percentage points (pp); positive
differences favor \texttt{lightRF}.
For regression, each ratio is \texttt{lightRF} divided by benchmark;
ratios below \(1\) favor \texttt{lightRF} and ratios above \(1\)
favor the benchmark.
\par
}

\begin{table}[H]
\centering
\caption{Synthetic regression performance of \texttt{lightRF} and
\texttt{randomForest}.}
\label{tab:synthetic-regression-rf}
\begingroup
\setlength{\tabcolsep}{5pt}
\renewcommand{\arraystretch}{1.15}
\resizebox{\linewidth}{!}{%
\begin{tabular}{@{}l*{6}{r}@{}}
\toprule
 & \multicolumn{3}{c}{Fit time}
 & \multicolumn{3}{c}{ReMSE} \\
\cmidrule(lr){2-4}\cmidrule(l){5-7}
DGP
& \texttt{lightRF} (s)
& \texttt{randomForest} (s)
& Reduction (\%)
& \texttt{lightRF}
& \texttt{randomForest}
& Ratio \\
\midrule
\texttt{reg\_friedman1}
 & 76 & 5{,}474 & +98.61 & 0.0645 & 0.0629 & 1.0259 \\
\texttt{reg\_sparse\_additive}
 & 142 & 7{,}992 & +98.22 & 0.0913 & 0.0896 & 1.0190 \\
\texttt{reg\_piecewise\_constant}
 & 98 & 6{,}529 & +98.50 & 0.0186 & 0.0177 & 1.0510 \\
\texttt{reg\_oblique\_boundary}
 & 117 & 7{,}304 & +98.39 & 0.0988 & 0.0935 & 1.0572 \\
\texttt{reg\_correlated\_signal}
 & 222 & 11{,}432 & +98.06 & 0.0425 & 0.0418 & 1.0176 \\
\texttt{reg\_high\_dim\_sparse}
 & 901 & 34{,}469 & +97.39 & 0.2333 & 0.2269 & 1.0283 \\
\texttt{reg\_heteroskedastic}
 & 146 & 8{,}205 & +98.22 & 0.3859 & 0.3854 & 1.0012 \\
\texttt{reg\_heavy\_tailed}
 & 115 & 7{,}422 & +98.45 & 0.3908 & 0.3939 & 0.9923 \\
\texttt{reg\_categorical\_main\_effects}
 & 68 & 5{,}419 & +98.75 & 0.1376 & 0.1297 & 1.0606 \\
\texttt{reg\_grouped\_categorical}
 & 58 & 4{,}605 & +98.75 & 0.2015 & 0.1908 & 1.0560 \\
\bottomrule
\end{tabular}%
}
\endgroup
\end{table}

\begin{table}[H]
\centering
\caption{Synthetic regression performance of \texttt{lightRF} and
\texttt{ranger}.}
\label{tab:synthetic-regression-ranger}
\begingroup
\setlength{\tabcolsep}{5pt}
\renewcommand{\arraystretch}{1.15}
\resizebox{\linewidth}{!}{%
\begin{tabular}{@{}l*{6}{r}@{}}
\toprule
 & \multicolumn{3}{c}{Fit time}
 & \multicolumn{3}{c}{ReMSE} \\
\cmidrule(lr){2-4}\cmidrule(l){5-7}
DGP
& \texttt{lightRF} (s)
& \texttt{ranger} (s)
& Reduction (\%)
& \texttt{lightRF}
& \texttt{ranger}
& Ratio \\
\midrule
\texttt{reg\_friedman1}
 & 76 & 353 & +78.41 & 0.0645 & 0.0653 & 0.9879 \\
\texttt{reg\_sparse\_additive}
 & 142 & 682 & +79.12 & 0.0913 & 0.0898 & 1.0172 \\
\texttt{reg\_piecewise\_constant}
 & 98 & 569 & +82.76 & 0.0186 & 0.0178 & 1.0465 \\
\texttt{reg\_oblique\_boundary}
 & 117 & 618 & +81.04 & 0.0988 & 0.0956 & 1.0333 \\
\texttt{reg\_correlated\_signal}
 & 222 & 1{,}184 & +81.23 & 0.0425 & 0.0420 & 1.0121 \\
\texttt{reg\_high\_dim\_sparse}
 & 901 & 5{,}019 & +82.06 & 0.2333 & 0.2290 & 1.0185 \\
\texttt{reg\_heteroskedastic}
 & 146 & 766 & +80.98 & 0.3859 & 0.3848 & 1.0026 \\
\texttt{reg\_heavy\_tailed}
 & 115 & 604 & +80.93 & 0.3908 & 0.3918 & 0.9976 \\
\texttt{reg\_categorical\_main\_effects}
 & 68 & 280 & +75.83 & 0.1376 & 0.1332 & 1.0331 \\
\texttt{reg\_grouped\_categorical}
 & 58 & 270 & +78.63 & 0.2015 & 0.1936 & 1.0404 \\
\bottomrule
\end{tabular}%
}
\endgroup
\end{table}

\begin{table}[H]
\centering
\caption{Synthetic classification performance of \texttt{lightRF} and
\texttt{randomForest}.}
\label{tab:synthetic-classification-rf}
\begingroup
\setlength{\tabcolsep}{5pt}
\renewcommand{\arraystretch}{1.15}
\resizebox{\linewidth}{!}{%
\begin{tabular}{@{}l*{9}{r}@{}}
\toprule
 & \multicolumn{3}{c}{Fit time}
 & \multicolumn{3}{c}{Accuracy}
 & \multicolumn{3}{c}{AUC} \\
\cmidrule(lr){2-4}\cmidrule(lr){5-7}\cmidrule(l){8-10}
DGP
& \texttt{lightRF} (s)
& \texttt{randomForest} (s)
& Reduction (\%)
& \texttt{lightRF} (\%)
& \texttt{randomForest} (\%)
& $\Delta$ (pp)
& \texttt{lightRF}
& \texttt{randomForest}
& $\Delta$ (pp) \\
\midrule
\texttt{cls\_logistic\_additive}
 & 116 & 342 & +66.16 & 78.02 & 78.14 & $-$0.12
 & 0.8425 & 0.8436 & $-$0.118 \\
\texttt{cls\_friedman\_binary}
 & 77 & 179 & +56.63 & 70.66 & 70.14 & +0.52
 & 0.7686 & 0.7675 & +0.108 \\
\texttt{cls\_xor\_parity}
 & 69 & 197 & +64.91 & 95.08 & 95.08 & +0.00
 & 0.9529 & 0.9527 & +0.011 \\
\texttt{cls\_checkerboard}
 & 85 & 263 & +67.80 & 91.42 & 92.00 & $-$0.58
 & 0.9197 & 0.9206 & $-$0.091 \\
\texttt{cls\_rare\_positive}
 & 130 & 401 & +67.68 & 93.38 & 93.46 & $-$0.08
 & 0.8511 & 0.8484 & +0.261 \\
\texttt{cls\_correlated\_redundant}
 & 200 & 631 & +68.34 & 76.20 & 76.82 & $-$0.62
 & 0.8488 & 0.8516 & $-$0.279 \\
\texttt{cls\_noisy\_labels}
 & 126 & 349 & +64.00 & 80.70 & 81.06 & $-$0.36
 & 0.8739 & 0.8731 & +0.085 \\
\texttt{cls\_categorical\_interaction}
 & 52 & 144 & +63.54 & 72.30 & 72.34 & $-$0.04
 & 0.7674 & 0.7680 & $-$0.062 \\
\texttt{cls\_high\_dim\_sparse}
 & 524 & 1{,}894 & +72.34 & 74.80 & 75.00 & $-$0.20
 & 0.8375 & 0.8380 & $-$0.052 \\
\texttt{cls\_radial\_boundary}
 & 120 & 362 & +66.97 & 89.50 & 89.28 & +0.22
 & 0.9568 & 0.9575 & $-$0.069 \\
\bottomrule
\end{tabular}%
}
\endgroup
\end{table}

\begin{table}[H]
\centering
\caption{Synthetic classification performance of \texttt{lightRF} and
\texttt{ranger}.}
\label{tab:synthetic-classification-ranger}
\begingroup
\setlength{\tabcolsep}{5pt}
\renewcommand{\arraystretch}{1.15}
\resizebox{\linewidth}{!}{%
\begin{tabular}{@{}l*{9}{r}@{}}
\toprule
 & \multicolumn{3}{c}{Fit time}
 & \multicolumn{3}{c}{Accuracy}
 & \multicolumn{3}{c}{AUC} \\
\cmidrule(lr){2-4}\cmidrule(lr){5-7}\cmidrule(l){8-10}
DGP
& \texttt{lightRF} (s)
& \texttt{ranger} (s)
& Reduction (\%)
& \texttt{lightRF} (\%)
& \texttt{ranger} (\%)
& $\Delta$ (pp)
& \texttt{lightRF}
& \texttt{ranger}
& $\Delta$ (pp) \\
\midrule
\texttt{cls\_logistic\_additive}
 & 116 & 661 & +82.50 & 78.02 & 78.14 & $-$0.12
 & 0.8425 & 0.8432 & $-$0.075 \\
\texttt{cls\_friedman\_binary}
 & 77 & 467 & +83.42 & 70.66 & 70.60 & +0.06
 & 0.7686 & 0.7683 & +0.035 \\
\texttt{cls\_xor\_parity}
 & 69 & 524 & +86.78 & 95.08 & 95.08 & +0.00
 & 0.9529 & 0.9524 & +0.050 \\
\texttt{cls\_checkerboard}
 & 85 & 575 & +85.30 & 91.42 & 91.98 & $-$0.56
 & 0.9197 & 0.9212 & $-$0.147 \\
\texttt{cls\_rare\_positive}
 & 130 & 723 & +82.08 & 93.38 & 93.42 & $-$0.04
 & 0.8511 & 0.8499 & +0.112 \\
\texttt{cls\_correlated\_redundant}
 & 200 & 943 & +78.82 & 76.20 & 77.30 & $-$1.10
 & 0.8488 & 0.8514 & -0.256 \\
\texttt{cls\_noisy\_labels}
 & 126 & 698 & +81.99 & 80.70 & 81.02 & $-$0.32
 & 0.8739 & 0.8730 & +0.097 \\
\texttt{cls\_categorical\_interaction}
 & 52 & 244 & +78.50 & 72.30 & 72.50 & $-$0.20
 & 0.7674 & 0.7670 & +0.040 \\
\texttt{cls\_high\_dim\_sparse}
 & 524 & 1{,}711 & +69.37 & 74.80 & 75.24 & $-$0.44
 & 0.8375 & 0.8386 & $-$0.110 \\
\texttt{cls\_radial\_boundary}
 & 120 & 650 & +81.61 & 89.50 & 89.44 & +0.06
 & 0.9568 & 0.9577 & $-$0.088 \\
\bottomrule
\end{tabular}%
}
\endgroup
\end{table}

\FloatBarrier
\subsubsection*{Fitting Time and Structure}
In regression \cref{tab:synthetic-regression-rf,tab:synthetic-regression-ranger}, \texttt{lightRF} reduced fitting time by a median of $98.42\%$ and $80.95\%$ versus \texttt{randomForest} and \texttt{ranger}, respectively. These reductions reach as high as $98.75\%$ against \texttt{randomForest} and $82.76\%$ against \texttt{ranger}. For maximum tree depth and leaf count, we average across datasets for each method before computing the percentage difference relative to the benchmark.
Compared to \texttt{ranger}, we observe that \texttt{lightRF} grew trees with roughly 12.3\% lower average max tree depth with essentially identical leaf count. Furthermore compared to \texttt{randomForest}, our forest grew trees with roughly 26.2\% lower average max tree depth and 52.6\% fewer leaves.

In classification \cref{tab:synthetic-classification-rf,tab:synthetic-classification-ranger}, \texttt{lightRF} achieved median fitting-time reductions of $82.03\%$ and $66.56\%$ versus \texttt{ranger} and \texttt{randomForest}, respectively. Comparing these reductions to the feature count $p$ of the DGPs from \cref{subsec:DGPs}, the general trend is that \texttt{lightRF} has larger reductions in fitting time against \texttt{ranger} for small $p$ and against \texttt{randomForest} for large $p$. Moreover, \texttt{lightRF} had 5\% more leaves than both benchmarks but approximately 23\% lower average max tree depth, suggesting that \texttt{lightRF} tends to construct less elongated and more balanced trees for synthetic binary classification data.

\begin{figure}[htbp]
  \centering
  \graphicspath{{paper/}}
  \includegraphics[trim=0bp 7bp 0bp 0bp,clip,width=\linewidth]{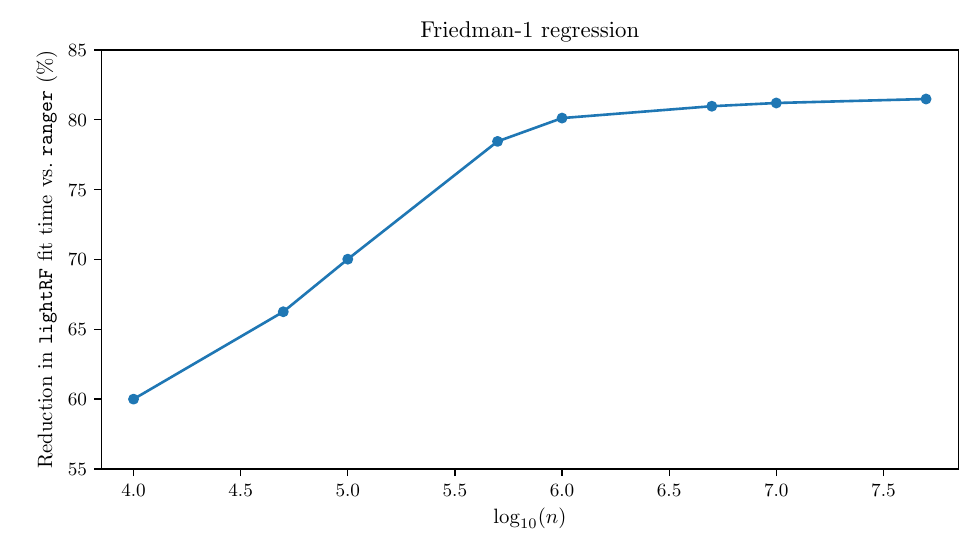}\par
  \caption{Percentage reduction in elapsed fitting time for \texttt{lightRF} relative to \texttt{ranger} on Friedman-1 regression data. Each point compares both method on the same $n$ training observations.}
  \label{fig:friedman1-fit-time}
\end{figure}

In the five-fold benchmark with $n=10^5$ observations per dataset, \texttt{lightRF} had a shorter mean fitting time than \texttt{ranger} on each of the 20 synthetic DGPs (\cref{tab:synthetic-regression-ranger,tab:synthetic-classification-ranger}).
We varied the training sample size $n$ for Friedman-1, the first DGP in \cref{subsec:DGPs}, and timed \texttt{lightRF} and \texttt{ranger} using eight threads per method on our server cluster.
We omitted \texttt{randomForest} from this sweep because it already averaged 91 minutes per fold on Friedman-1 in the $n=10^5$ benchmark (\cref{tab:synthetic-regression-rf}), which would massively blow up for $n \ge 10^7$.
The fitting-time reduction for \texttt{lightRF} relative to \texttt{ranger} rose from $60\%$ at $n=10^4$ to over $81\%$ at $n=5\times10^7$ (\cref{fig:friedman1-fit-time}). The fitting-time reduction begins to level off around $n=10^6$ observations, rising by only another 1.4 percentage points as the sample size grows to $n = 5 \times 10^7$. The roughly fivefold speedup over ranger in this range is consistent with a tradeoff between the cost of computing cumulative response sums in feature order and the time \texttt{lightRF} saves by evaluating fewer candidate splits.

\FloatBarrier

\subsubsection*{TOST Results}

\begin{table}[H]
\centering
\caption{TOST results for the synthetic benchmarks at $\alpha=0.05$.
Each comparison weights its 10 datasets equally.}
\label{tab:tost-synthetic}
\small
\setlength{\tabcolsep}{5pt}
\renewcommand{\arraystretch}{1.15}
\begin{tabular}{@{}llrccc@{}}
\toprule
Comparison & Metric & Estimate & $90\%$ Confidence Interval
& TOST $p$-value & Equivalent \\
\midrule
\cref{tab:synthetic-regression-rf}
& ReMSE ratio & $1.0306$
& $[1.0282,\,1.0331]$
& $6.22\times10^{-12}$ & Yes \\
\midrule
\cref{tab:synthetic-regression-ranger}
& ReMSE ratio & $1.0188$
& $[1.0168,\,1.0207]$
& $2.16\times10^{-19}$ & Yes \\
\midrule
\cref{tab:synthetic-classification-rf}
& Accuracy (pp) & $-0.1260$
& $[-0.2151,\,-0.0369]$
& $5.42\times10^{-16}$ & Yes \\

& AUC (pp) & $-0.0206$
& $[-0.0875,\,0.0463]$
& $2.52\times10^{-10}$ & Yes \\
\midrule
\cref{tab:synthetic-classification-ranger}
& Accuracy (pp) & $-0.2660$
& $[-0.3728,\,-0.1592]$
& $2.41\times10^{-10}$ & Yes \\

& AUC (pp) & $-0.0341$
& $[-0.0789,\,0.0106]$
& $3.79\times10^{-23}$ & Yes \\
\bottomrule
\end{tabular}

\medskip
\begin{minipage}{\linewidth}
\footnotesize
% Regression estimates are geometric means of dataset-wise
% \texttt{lightRF}/baseline mean ReMSE ratios, with equivalence bounds
% $[1/1.05,\,1.05]$; tests are conducted on the log scale and
% confidence intervals are exponentiated.
% Classification estimates are mean \texttt{lightRF} minus baseline
% differences, expressed in percentage points (pp), with equivalence
% bounds $[-1,\,1]$ pp.
Approximate confidence intervals and unadjusted TOST $p$-values use within-dataset fold variances and paired between-method covariances, with the delta method for regression and Welch--Satterthwaite effective degrees of freedom. These approximations do not include an additional correction for dependence between CV folds. The displayed 90\% confidence intervals and TOST $p$-values are unadjusted for multiple comparisons. Applying Holm adjustment across the two baseline comparisons within each metric and benchmark collection leaves the reported equivalence decisions unchanged.
\end{minipage}
\end{table}

As per \cref{tab:tost-synthetic}, we meet the equivalence criterion for accuracy, AUC, and ReMSE as described in \cref{subsec:perf_metrics}. This result, alongside \cref{tab:synthetic-classification-ranger,tab:synthetic-classification-rf,tab:synthetic-regression-ranger,tab:synthetic-regression-rf}, corroborates our objective of constructing a forest with meaningfully reduced fitting time and comparable aggregate predictive performance (even though individual datasets may exceed these margins).  

\subsubsection*{Feature Importance}

% Requires \usepackage{booktabs}
\begin{table}[H]
\centering
\caption{Feature importance mean AUC scores on synthetic datasets.}
\label{tab:synthetic-feature-importance}
\begin{tabular}{llccc}
\toprule
Task & Importance & \texttt{lightRF} & \texttt{ranger} & \texttt{randomForest} \\
\midrule
Regression     & Permutation (MDA) & 1.0000 & 1.0000 & 1.0000 \\
               & Impurity (MDI)    & 0.9984 & 0.9984 & 0.9984 \\
\midrule
Classification & Permutation (MDA) & 0.9682 & 0.9686 & 0.9694 \\
               & Gini (MDI)        & 0.9571 & 0.9571 & 0.9571 \\
\bottomrule
\end{tabular}

\par\smallskip
\begin{minipage}{\linewidth}
\footnotesize
\raggedright
Entries are arithmetic means across ten datasets per task from the earlier, separate feature-importance experiment, which used the previous start-selection rule.
Signal-ranking AUC is the fraction of signal--nonsignal feature pairs
in which the signal feature receives higher importance, with half credit
assigned to ties. Higher AUC indicates better signal recovery.
Permutation importance, also known as mean decrease in accuracy (MDA), measures the
increase in held-out MSE for regression or misclassification error for
classification after shuffling a feature.
MDI (mean decrease in impurity) averages each feature's total
split-impurity reduction across trees, using RSS reduction for regression
and sample-size-weighted Gini reduction for classification.
\end{minipage}
\end{table}

In our implemented \texttt{lightRF} package, we support feature importance measurement through permutation and impurity importance. \cref{tab:synthetic-feature-importance} captures the performance of the three methods compared to the ground truth via mean signal-ranking AUC scoring. We observe that \texttt{lightRF} is mostly identical to \texttt{ranger} and \texttt{randomForest} in its ability to rank signal features above nonsignal features.

% \newpage
\section{Data Analysis}\label{sec:realdata}
In this section, we study \texttt{lightRF}'s performance on 20 OpenML datasets with dataset IDs provided in the tables. The datasets were chosen at random, and they span a wide range of application domains and feature cardinalities. For preprocessing categorical features, we elected to use target-guided ordinal encoding rather than one-hot encoding since the latter would scale feature count significantly and some of our datasets have many predictors. In each fold, we order the levels using only the training responses. In addition, we denote a feature's cardinality as high if the cardinality of the set of its distinct values in our dataset is more than 100; otherwise, we denote it as low. The results for $n = 10^5$ data entries, 1000 trees, 5-fold CV, and the same hyperparameters as in \cref{subsec:hyperparam} can be found in \cref{tab:openml-regression-randomforest,tab:openml-regression-ranger,tab:openml-classification-rf,tab:openml-classification-ranger}. Once again, we use single-threading for \texttt{lightRF} and \texttt{ranger} for a fair comparison. For these $n=10^5$ experiments, all three packages were built with compiler optimization level \texttt{-O2}. 

\subsection*{Regression and Classification Tables}

\begin{table}[H]
\centering
\caption{OpenML regression performance of \texttt{lightRF} versus \texttt{randomForest}.}
\label{tab:openml-regression-randomforest}
\begingroup
\setlength{\tabcolsep}{5pt}
\renewcommand{\arraystretch}{1.15}
\resizebox{\linewidth}{!}{%
\begin{tabular}{@{}l*{8}{r}@{}}
\toprule
  & \multicolumn{2}{c}{Feature Cardinality}
  & \multicolumn{3}{c}{Fit time}
  & \multicolumn{3}{c}{ReMSE} \\
\cmidrule(lr){2-3}
\cmidrule(lr){4-6}
\cmidrule(l){7-9}
Dataset
  & High & Low
  & \texttt{lightRF} (s) & \texttt{randomForest} (s) & Reduction (\%)
  & \texttt{lightRF} & \texttt{randomForest} & Ratio \\
\midrule
\texttt{nyc-taxi-green-dec-2016} (id: 44018)
  & 1 & 8
  & 73 & 5{,}176 & +98.58
  & 0.3894 & 0.3918 & 0.9938 \\
\texttt{delays\_zurich\_transport} (id: 40753)
  & 6 & 8
  & 104 & 6{,}164 & +98.30
  & 1.1854 & 2.6428 & 0.4485 \\
\texttt{Airlines\_DepDelay\_1M} (id: 42721)
  & 5 & 4
  & 86 & 5{,}617 & +98.48
  & 0.9752 & 0.9950 & 0.9801 \\
\texttt{BNG(auto\_price)} (id: 1189)
  & 14 & 1
  & 138 & 7{,}381 & +98.13
  & 0.3695 & 0.3672 & 1.0062 \\
\texttt{BNG(cpu\_act)} (id: 1190)
  & 21 & 0
  & 203 & 9{,}239 & +97.80
  & 0.5112 & 0.5099 & 1.0025 \\
\texttt{reddit\_opinion\_climate\_change} (id: 46730)
  & 17 & 4
  & 129 & 6{,}830 & +98.11
  & 0.2202 & 0.2328 & 0.9457 \\
\texttt{jigsaw-unintended-bias-in-toxicity} (id: 46703)
  & 12 & 33
  & 104 & 3{,}047 & +96.57
  & 0.8619 & 0.9207 & 0.9362 \\
\texttt{medical\_charges} (id: 43928)
  & 8 & 4
  & 103 & 6{,}194 & +98.34
  & 0.0656 & 0.0615 & 1.0679 \\
\texttt{black\_friday} (id: 44042)
  & 0 & 9
  & 52 & 2{,}924 & +98.23
  & 0.3741 & 0.3761 & 0.9947 \\
\texttt{fps-in-video-games} (id: 42737)
  & 8 & 35
  & 243 & 9{,}009 & +97.30
  & 0.3211 & 0.3325 & 0.9658 \\
\bottomrule
\end{tabular}%
}
\endgroup
\end{table}

\begin{table}[H]
\centering
\caption{OpenML regression performance of \texttt{lightRF} versus \texttt{ranger}.}
\label{tab:openml-regression-ranger}
\begingroup
\setlength{\tabcolsep}{5pt}
\renewcommand{\arraystretch}{1.15}
\resizebox{\linewidth}{!}{%
\begin{tabular}{@{}l*{8}{r}@{}}
\toprule
  & \multicolumn{2}{c}{Feature Cardinality}
  & \multicolumn{3}{c}{Fit time}
  & \multicolumn{3}{c}{ReMSE} \\
\cmidrule(lr){2-3}
\cmidrule(lr){4-6}
\cmidrule(l){7-9}
Dataset
  & High & Low
  & \texttt{lightRF} (s) & \texttt{ranger} (s) & Reduction (\%)
  & \texttt{lightRF} & \texttt{ranger} & Ratio \\
\midrule
\texttt{nyc-taxi-green-dec-2016} (id: 44018)
  & 1 & 8
  & 73 & 147 & +50.19
  & 0.3894 & 0.3893 & 1.0002 \\
\texttt{delays\_zurich\_transport} (id: 40753)
  & 6 & 8
  & 104 & 214 & +51.27
  & 1.1854 & 1.3870 & 0.8546 \\
\texttt{Airlines\_DepDelay\_1M} (id: 42721)
  & 5 & 4
  & 86 & 178 & +51.93
  & 0.9752 & 0.9770 & 0.9982 \\
\texttt{BNG(auto\_price)} (id: 1189)
  & 14 & 1
  & 138 & 576 & +76.11
  & 0.3695 & 0.3665 & 1.0082 \\
\texttt{BNG(cpu\_act)} (id: 1190)
  & 21 & 0
  & 203 & 879 & +76.92
  & 0.5112 & 0.5081 & 1.0061 \\
\texttt{reddit\_opinion\_climate\_change} (id: 46730)
  & 17 & 4
  & 129 & 316 & +59.12
  & 0.2202 & 0.2307 & 0.9542 \\
\texttt{jigsaw-unintended-bias-in-toxicity} (id: 46703)
  & 12 & 33
  & 104 & 140 & +25.16
  & 0.8619 & 0.9157 & 0.9413 \\
\texttt{medical\_charges} (id: 43928)
  & 8 & 4
  & 103 & 225 & +54.43
  & 0.0656 & 0.0643 & 1.0204 \\
\texttt{black\_friday} (id: 44042)
  & 0 & 9
  & 52 & 126 & +59.03
  & 0.3741 & 0.3737 & 1.0009 \\
\texttt{fps-in-video-games} (id: 42737)
  & 8 & 35
  & 243 & 622 & +60.90
  & 0.3211 & 0.3211 & 1.0000 \\
\bottomrule
\end{tabular}%
}
\endgroup
\end{table}

% \subsection*{Classification}

\begin{table}[H]
\centering
\caption{OpenML classification performance of \texttt{lightRF} and
\texttt{randomForest}.}
\label{tab:openml-classification-rf}
\begingroup
\setlength{\tabcolsep}{5pt}
\renewcommand{\arraystretch}{1.15}
\resizebox{\linewidth}{!}{%
\begin{tabular}{@{}l*{11}{r}@{}}
\toprule
 & \multicolumn{2}{c}{Feature Cardinality}
 & \multicolumn{3}{c}{Fit time}
 & \multicolumn{3}{c}{Accuracy}
 & \multicolumn{3}{c}{AUC} \\
\cmidrule(lr){2-3}
\cmidrule(lr){4-6}
\cmidrule(lr){7-9}
\cmidrule(l){10-12}
Dataset
& High
& Low
& \texttt{lightRF} (s)
& \texttt{randomForest} (s)
& Reduction (\%)
& \texttt{lightRF} (\%)
& \texttt{randomForest} (\%)
& $\Delta$ (pp)
& \texttt{lightRF}
& \texttt{randomForest}
& $\Delta$ (pp) \\
\midrule
\texttt{SantanderCustomerSatisfaction} (id: 45566)
 & 200 & 0
 & 948 & 3{,}974 & +76.14 & 90.04 & 90.04 & +0.00
 & 0.8636 & 0.8441 & +1.950 \\
\texttt{BNG(spambase)} (id: 40515)
 & 0 & 57
 & 503 & 2{,}456 & +79.54 & 66.60 & 66.61 & +0.00
 & 0.5768 & 0.5772 & $-$0.031 \\
\texttt{Click\_prediction\_small} (id: 1218)
 & 9 & 2
 & 94 & 208 & +54.98 & 83.89 & 83.91 & $-$0.02
 & 0.6967 & 0.6937 & +0.299 \\
\texttt{porto-seguro} (id: 42206)
 & 5 & 32
 & 185 & 564 & +67.28 & 96.32 & 96.33 & +0.00
 & 0.5970 & 0.5970 & +0.004 \\
\texttt{BNG(adult)} (id: 1182)
 & 2 & 12
 & 84 & 194 & +56.56 & 86.28 & 86.34 & $-$0.06
 & 0.9043 & 0.9041 & +0.016 \\
\texttt{colon} (id: 45665)
 & 62 & 0
 & 224 & 877 & +74.42 & 94.77 & 94.77 & $-$0.01
 & 0.9913 & 0.9912 & +0.007 \\
\texttt{Customer\_Churn\_Classification} (id: 46362)
 & 13 & 11
 & 127 & 347 & +63.27 & 86.19 & 86.21 & $-$0.03
 & 0.8804 & 0.8802 & +0.017 \\
\texttt{jigsaw\_unintended\_bias100K} (id: 46654)
 & 12 & 32
 & 71 & 199 & +64.33 & 96.41 & 97.29 & $-$0.88
 & 0.9921 & 0.9927 & $-$0.065 \\
\texttt{cdc\_diabetes} (id: 46841)
 & 0 & 21
 & 111 & 305 & +63.61 & 86.64 & 86.62 & +0.02
 & 0.8098 & 0.8085 & +0.129 \\
\texttt{customer\_satisfaction\_in\_airline} (id: 46920)
 & 3 & 18
 & 101 & 265 & +61.97 & 95.27 & 95.35 & $-$0.08
 & 0.9919 & 0.9920 & $-$0.007 \\
\bottomrule
\end{tabular}%
}
\endgroup
\end{table}

\begin{table}[H]
\centering
\caption{OpenML classification performance of \texttt{lightRF} and
\texttt{ranger}.}
\label{tab:openml-classification-ranger}
\begingroup
\setlength{\tabcolsep}{5pt}
\renewcommand{\arraystretch}{1.15}
\resizebox{\linewidth}{!}{%
\begin{tabular}{@{}l*{11}{r}@{}}
\toprule
 & \multicolumn{2}{c}{Feature Cardinality}
 & \multicolumn{3}{c}{Fit time}
 & \multicolumn{3}{c}{Accuracy}
 & \multicolumn{3}{c}{AUC} \\
\cmidrule(lr){2-3}
\cmidrule(lr){4-6}
\cmidrule(lr){7-9}
\cmidrule(l){10-12}
Dataset
& High
& Low
& \texttt{lightRF} (s)
& \texttt{ranger} (s)
& Reduction (\%)
& \texttt{lightRF} (\%)
& \texttt{ranger} (\%)
& $\Delta$ (pp)
& \texttt{lightRF}
& \texttt{ranger}
& $\Delta$ (pp) \\
\midrule
\texttt{SantanderCustomerSatisfaction} (id: 45566)
& 200 & 0
 & 948 & 2{,}808 & +66.24 & 90.04 & 90.04 & +0.00
 & 0.8636 & 0.8441 & +1.954 \\
\texttt{BNG(spambase)} (id: 40515)
 & 0 & 57
 & 503 & 341 & $-$47.46 & 66.60 & 66.62 & $-$0.02
 & 0.5768 & 0.5773 & $-$0.041 \\
\texttt{Click\_prediction\_small} (id: 1218)
 & 9 & 2
 & 94 & 347 & +73.03 & 83.89 & 83.88 & +0.01
 & 0.6967 & 0.6943 & +0.238 \\
\texttt{porto-seguro} (id: 42206)
 & 5 & 32
 & 185 & 268 & +31.26 & 96.32 & 96.32 & +0.00
 & 0.5970 & 0.6001 & $-$0.307 \\
\texttt{BNG(adult)} (id: 1182)
 & 2 & 12
 & 84 & 182 & +53.71 & 86.28 & 86.30 & $-$0.02
 & 0.9043 & 0.9041 & +0.021 \\
\texttt{colon} (id: 45665)
 & 62 & 0
 & 224 & 566 & +60.37 & 94.77 & 94.77 & $-$0.01
 & 0.9913 & 0.9912 & +0.007 \\
\texttt{Customer\_Churn\_Classification} (id: 46362)
 & 13 & 11
 & 127 & 246 & +48.15 & 86.19 & 86.23 & $-$0.04
 & 0.8804 & 0.8801 & +0.029 \\
\texttt{jigsaw\_unintended\_bias100K} (id: 46654)
 & 12 & 32
 & 71 & 31 & $-$126.17 & 96.41 & 97.38 & $-$0.97
 & 0.9921 & 0.9926 & $-$0.049 \\
\texttt{cdc\_diabetes} (id: 46841)
 & 0 & 21
 & 111 & 188 & +41.00 & 86.64 & 86.64 & +0.01
 & 0.8098 & 0.8092 & +0.058 \\
\texttt{customer\_satisfaction\_in\_airline} (id: 46920)
 & 3 & 18
 & 101 & 149 & +32.36 & 95.27 & 95.34 & $-$0.07
 & 0.9919 & 0.9920 & $-$0.006 \\
\bottomrule
\end{tabular}%
}
\endgroup
\end{table}

\subsection*{Fitting Time and Structure}

In regression \cref{tab:openml-regression-ranger,tab:openml-regression-randomforest}, \texttt{lightRF} reduced fitting time relative to \texttt{randomForest} by a median of $98.18\%$, reaching as much as $98.58\%$. These reductions are smaller but still substantial versus \texttt{ranger}; the median reduction is $56.73\%$, with reductions on all ten datasets. This is reasonable given \texttt{ranger}'s advantage in preprocessing discrete predictors. On the other hand, we observe more than $75\%$ reductions in fitting time for \texttt{BNG(cpu\_act)} and \texttt{BNG(auto\_price)}, which is perhaps unsurprising as these two datasets consist almost entirely of high-cardinality features. Moreover, \texttt{lightRF} had roughly 8\% lower max tree depth than \texttt{ranger} and relatively unchanged leaf count. Compared to \texttt{randomForest}, \texttt{lightRF} reported 37\% lower max tree depth and 56\% fewer leaves.

In classification \cref{tab:openml-classification-rf,tab:openml-classification-ranger}, \texttt{lightRF} achieved median fitting-time reductions of $63.97\%$ versus \texttt{randomForest} and $44.58\%$ versus \texttt{ranger}. Once again, \texttt{lightRF} has noticeably shorter fitting times on \texttt{SantanderCustomerSatisfaction} and \texttt{colon}, whose predictors are all high-cardinality. Moreover, \texttt{lightRF} had 1.0\% more leaves than both benchmarks but average maximum tree depth was roughly 16\% lower, suggesting that \texttt{lightRF} tends to construct more balanced trees for real binary classification data.

\subsection*{TOST Results}

\begin{table}[H]
\centering
\caption{TOST results for the OpenML benchmarks at $\alpha=0.05$.
Each comparison weights its datasets equally.}
\label{tab:tost-openml}
\small
\setlength{\tabcolsep}{5pt}
\renewcommand{\arraystretch}{1.15}
\begin{tabular}{@{}llrccc@{}}
\toprule
Comparison & Metric & Estimate & $90\%$ Confidence Interval
& TOST $p$-value & Equivalent \\
\midrule
\cref{tab:openml-regression-randomforest}
& ReMSE ratio & $0.9125$
& $[0.8521,\,0.9771]$
& $0.8730$ & No \\
\midrule
\shortstack[l]{\cref{tab:openml-regression-randomforest}\\
(excluding Zurich)}
& ReMSE ratio & $0.9874$
& $[0.9819,\,0.9930]$
& $3.61\times10^{-5}$ & Yes \\
\midrule
\cref{tab:openml-regression-ranger}
& ReMSE ratio & $0.9772$
& $[0.9666,\,0.9879]$
& $0.0020$ & Yes \\
\midrule
\cref{tab:openml-classification-rf}
& Accuracy (pp) & $-0.1043$
& $[-0.1997,\,-0.0089]$
& $1.43\times10^{-5}$ & Yes \\

& AUC (pp) & $+0.2318$
& $[0.1860,\,0.2775]$
& $7.38\times10^{-8}$ & Yes \\
\midrule
\cref{tab:openml-classification-ranger}
& Accuracy (pp) & $-0.1102$
& $[-0.2069,\,-0.0134]$
& $1.62\times10^{-5}$ & Yes \\

& AUC (pp) & $+0.1904$
& $[0.1661,\,0.2146]$
& $5.07\times10^{-16}$ & Yes \\
\bottomrule
\end{tabular}

\medskip
\begin{minipage}{\linewidth}
\footnotesize
% Regression estimates are geometric means of dataset-wise
% \texttt{lightRF}/baseline ReMSE ratios, with equivalence bounds
% $[1/1.05,\,1.05]$; tests are conducted on the log scale and
% confidence intervals are exponentiated.
% Classification estimates are mean \texttt{lightRF} minus baseline
% differences, expressed in percentage points (pp), with equivalence
% bounds $[-1,\,1]$ pp.
Approximate confidence intervals and unadjusted TOST $p$-values use within-dataset fold variances and paired between-method covariances, with the delta method for regression and Welch--Satterthwaite effective degrees of freedom. These approximations do not include an additional correction for dependence between CV folds. The displayed 90\% confidence intervals and TOST $p$-values are unadjusted for multiple comparisons. Applying Holm adjustment across the two baseline comparisons within each metric and benchmark collection leaves the reported equivalence decisions unchanged.
\end{minipage}
\end{table}

As per \cref{tab:tost-openml}, we meet the equivalence criterion for accuracy, AUC, and ReMSE as described in \cref{subsec:perf_metrics}, with the sole exception of the \texttt{randomForest} ReMSE comparison including Zurich. One possible cause is a limitation in \texttt{randomForest}'s codebase; we cannot strictly enforce a minimum leaf size of 5 for regression which, in turn, causes the trees to perform poorly if grown to purity against large outliers. Nevertheless, ReMSE values for all 3 methods corresponded to negative $R^2$ values for the Zurich dataset, which suggests forests without thorough data preprocessing may not be appropriate for this outlier-heavy dataset to begin with.

\subsection*{Scaling up to $n=10^6$ sample size}
The primary purpose of this subsection is to examine how percentage reductions in fitting time change with dataset size $n$ on OpenML regression data. Due to limited RAM on our server cluster, in order to compare to \texttt{randomForest} we used 100 trees per method instead of 1000 trees. This experiment uses a single train/test split. All three packages were built with \texttt{-O2}.

\begin{table}[H]
\centering
\caption{OpenML regression fitting times and percentage reductions with a
sample-size cap of $n=10^6$.}
\label{tab:openml-regression-million-speedup}
\begingroup
\setlength{\tabcolsep}{5pt}
\renewcommand{\arraystretch}{1.15}
\resizebox{\linewidth}{!}{%
\begin{tabular}{@{}l*{5}{r}@{}}
\toprule
& \multicolumn{3}{c}{Fit time (s)}
& \multicolumn{2}{c}{Reduction (\%)} \\
\cmidrule(lr){2-4}\cmidrule(l){5-6}
Dataset
& \texttt{lightRF}
& \texttt{ranger}
& \texttt{randomForest}
& vs.\ \texttt{ranger}
& vs.\ \texttt{randomForest} \\
\midrule
\texttt{nyc-taxi-green-dec-2016} (id: 44018)$^\dagger$
& 39 & 177 & 31{,}100 & +78.17 & +99.88 \\
\texttt{delays\_zurich\_transport} (id: 40753)
& 98 & 385 & 92{,}380 & +74.67 & +99.89 \\
\texttt{Airlines\_DepDelay\_1M} (id: 42721)
& 76 & 370 & 106{,}807 & +79.32 & +99.93 \\
\texttt{BNG(auto\_price)} (id: 1189)
& 137 & 954 & 118{,}357 & +85.61 & +99.88 \\
\texttt{BNG(cpu\_act)} (id: 1190)
& 193 & 1{,}594 & 126{,}188 & +87.92 & +99.85 \\
\texttt{reddit\_opinion\_climate\_change} (id: 46730)
& 103 & 461 & 44{,}189 & +77.67 & +99.77 \\
\texttt{jigsaw-unintended-bias-in-toxicity} (id: 46703)
& 95 & 234 & 11{,}078 & +59.30 & +99.14 \\
\texttt{medical\_charges} (id: 43928)$^\dagger$
& 16 & 46 & 1{,}947 & +65.09 & +99.18 \\
\texttt{black\_friday} (id: 44042)$^\dagger$
& 7 & 22 & 581 & +68.89 & +98.80 \\
\texttt{fps-in-video-games} (id: 42737)$^\dagger$
& 95 & 273 & 14{,}743 & +65.29 & +99.36 \\
\bottomrule
\end{tabular}%
}
\endgroup

\par\medskip
\begin{minipage}{\linewidth}
\small
$\dagger$ Total rows below the cap: NYC taxi, 581,835;
medical charges, 188,806; Black Friday, 166,821;
video game FPS, 425,833.
The other six datasets used $10^6$ rows.
\end{minipage}
\end{table}

Comparing \cref{tab:openml-regression-ranger,tab:openml-regression-randomforest,tab:openml-regression-million-speedup}, the median fitting-time reduction increases from $56.73\%$ to $76.17\%$ relative to \texttt{ranger} and from $98.18\%$ to $99.81\%$ relative to \texttt{randomForest}. These median reductions are larger at the higher sample size cap, although changes vary across datasets and the experiments use different tree counts and evaluation splits, so these comparisons do not isolate the effect of sample size. For example, compared to \texttt{ranger}, \texttt{lightRF} reduced fitting time on \texttt{jigsaw-\allowbreak{}unintended-\allowbreak{}bias-\allowbreak{}in-\allowbreak{}toxicity} by $59.30\%$ for $n=10^6$ per \cref{tab:openml-regression-million-speedup} and by $25.16\%$ for $n=10^5$ per \cref{tab:openml-regression-ranger}.
On all ten OpenML regression datasets, \texttt{lightRF} saved a larger fraction of \texttt{ranger}'s fitting time at the higher sample size cap, consistent with the Friedman-1 trend in \cref{fig:friedman1-fit-time}.

% \newpage
\section{Discussion}\label{sec:conclusion}

In this work, we develop a random forest variant whose split search differs from that of traditional CART. CART's exhaustive split search over candidates becomes computationally expensive with large sample size and continuous predictor count. We propose \texttt{lightRF}, a random forest implementation utilizing a first-order gradient guided split search to vastly decrease the candidate splits considered. Furthermore, we connect this problem to the change point literature and prove fixed-node consistency for an asymptotic version of \texttt{lightRF}'s gradient search under a single change point in mean data generating process, subject to \cref{ass:int_boundary,ass:error,ass:bandwidth,ass:schedule,ass:retention}. Across synthetic and OpenML benchmarks for regression and classification datasets, \texttt{lightRF} achieves substantial reductions in fitting time relative to \texttt{randomForest} and \texttt{ranger} while maintaining comparable predictive performance. 

There are several directions for future work. 
First, our proof for single change point in mean consistency could be extended to multiple change point in mean consistency if the problem is reformulated as finding ``all correct splits eventually." 
Second, perhaps there is room to incorporate binning attributes (like in  \texttt{ranger}) that allow one to reuse much of the framework of \cref{alg:gradrf-node-split} with slight modifications to the gradient calculations, taking multiplicity of the bins into account. 
Third, we only considered first-order gradient methods for a simple proof of concept but would want to explore higher-order gradient methods in the future. 
Fourth, the somewhat unintuitive lower max depth and higher leaf count of \texttt{lightRF} compared to our benchmarks while maintaining predictive performance may motivate studying the inherent structure of the trees \texttt{lightRF} produces. 
Fifth, the change point literature is rich and well-studied, and there may exist more results and ideas that can be ported to random forest literature. 
Sixth, it would be of interest to compare \texttt{lightRF} to other tree-ensemble variants such as \texttt{XGBoost} \citep{chen2016xgboost} and \texttt{LightGBM} \citep{ke2017lightgbm}. 
Finally, we believe that exploring a statistically motivated stopping criterion could allow node splitting to terminate earlier than under conventional gradient-search convergence.

\section*{Acknowledgements}
SB acknowledges partial support from NSF CAREER award DMS-2239102, NSF awards
DMS-1812128, DMS-2210675, and NIH awards R01GM135926, R21NS120227. The authors acknowledge the use of AI in polishing the codebase and take full responsibility for the paper.

% \newpage
\bibliographystyle{abbrvnat}
\bibliography{lightRF}

% \newpage
\appendix
\crefalias{section}{appendix}
\section{Second derivative of $f(c)$}\label{app:second-derivative}
We derive $f''(c)$ with the intention of applying a second-derivative test to the roots obtained from $f'(c) = 0$. For brevity, we shorthand the explicit dependence on $c$: $P_L \equiv P_L(c), \mu_L \equiv \mu_L(c)$, $\mu_R \equiv \mu_R(c)$, and $\mu_c \equiv \mu_c(c)$. From \eqref{eq:derivative_muL_PL}, 
\[ \mu_L' P_L + \mu_L p_X(c) = \mu_L' P_L +  \mu_L P_L'   = \frac{\di \,}{\di c} \mu_L P_L = p_X(c) \mu_c,\]
which rearranges to 
\[ \mu_L' = \frac{p_X(c) \paren{\mu_c - \mu_L}}{P_L}. \]
Similarly, we get 
\[ \mu_R' = \frac{p_X(c) \paren{\mu_R - \mu_c}}{1- P_L}.\]
In addition to our assumptions from the footnote, we assume for the following second-derivative calculation that the density and conditional mean are continuously differentiable in a neighborhood of $c$.
Using \eqref{eq:gradient_threshold} and the identity $(a-b)^2-(a-c)^2=-(b-c)(2a-b-c)$, we obtain
\begin{align}
    f''(c)
    &= \frac{\di \,}{\di c} \paren{- p_X(c)(\mu_L - \mu_R) (2\mu_c - \mu_L - \mu_R)} \notag \\ 
    &= \frac{\di \,}{\di c} p_X(c) \bracks{\paren{\mu_c - \mu_L}^2 - \paren{\mu_c - \mu_R}^2} \notag\\ 
    &= p_X'(c) \bracks{\paren{\mu_c - \mu_L}^2 - \paren{\mu_c - \mu_R}^2} + 2 p_X(c) \bracks{\paren{\mu_c - \mu_L}\paren{\mu_c' - \mu_L'} - \paren{\mu_c - \mu_R}\paren{\mu_c' - \mu_R'}} \notag\\ 
    &= p_X'(c) \bracks{\paren{\mu_c - \mu_L}^2 - \paren{\mu_c - \mu_R}^2} \notag\\
    &\hphantom{==} + 2 p_X(c) \bracks{\paren{\mu_c - \mu_L}\paren{\mu_c' - \frac{p_X(c) \paren{\mu_c - \mu_L}}{P_L}} - \paren{\mu_c - \mu_R}\paren{\mu_c' + \frac{p_X(c) \paren{\mu_c - \mu_R}}{1- P_L}}}  \notag\\ 
    &= p_X'(c) \bracks{\paren{\mu_c - \mu_L}^2 - \paren{\mu_c - \mu_R}^2} + 2 p_X(c) \mu_c' \bracks{\paren{\mu_c - \mu_L} - \paren{\mu_c - \mu_R}} \notag\\
    &\hphantom{==} - 2 p_X(c)^2 \bracks{\frac{\paren{\mu_c - \mu_L}^2}{P_L} + \frac{\paren{\mu_c - \mu_R}^2}{1 - P_L}} \notag\\ 
    &= -p_X'(c) (\mu_L - \mu_R) (2\mu_c - \mu_L - \mu_R) - 2 p_X(c) \mu_c' \paren{\mu_L - \mu_R}  \notag \\
    &\hphantom{==} - 2 p_X(c)^2 \bracks{\frac{\paren{\mu_c - \mu_L}^2}{P_L} + \frac{\paren{\mu_c - \mu_R}^2}{1 - P_L}}. \label{eq:rss-second-derivative}
\end{align}

Suppose $p_X(c) = 0$ and its derivative exists. Then,
\[ \frac{p_X(c+h) - p_X(c)}{h} = \frac{p_X(c+h)}{h}.\]
By the nonnegativity of $p_X$ since it's a probability density function, we know $p_X(c+h) \ge 0$ for any $h$. Hence, 
\[ 0 \le \lim_{h \downarrow 0} \frac{p_X(c+h)}{h} = p_X'(c) = \lim_{h \uparrow 0} \frac{p_X(c+h)}{h} \le 0,\]
which means $p_X'(c) = 0$. Plugging this into \eqref{eq:rss-second-derivative} gives $f''(c) = 0$ which is inconclusive. 

Instead, suppose $2\mu_c - \mu_L - \mu_R = 0$. Then, 
\[ \mu_c - \mu_L = - \frac{\mu_L - \mu_R}{2} \text { and } \mu_c - \mu_R = \frac{\mu_L - \mu_R}{2}. \]
Substituting this into \eqref{eq:rss-second-derivative} gives 
\begin{equation}
    f''(c) = - \frac{p_X(c)^2 \paren{\mu_L - \mu_R}^2}{2 P_L (1-P_L)} - 2 p_X(c) \mu_c' \paren{\mu_L - \mu_R}. \label{eq:rss-stationary-curvature}
\end{equation}
If $p_X(c) > 0$, \eqref{eq:rss-stationary-curvature} shows that the second derivative test only guarantees that the stationary point is a local minimum when 
\[ \mu_c' \paren{\mu_L - \mu_R} < - \frac{p_X(c) \paren{\mu_L - \mu_R}^2}{4 P_L (1 - P_L)}.\]

As a result, we find that computing the exact $c$ that minimizes $f(c)$ via first and second derivative tests is not reliable. Ultimately, this motivated our choice of gradient optimization methods to compute the minima. 

\section{Proof of \cref{prop:rss-gini-equiv}}\label{app:rss-gini-equiv-proof}

Since this statement is for binary labeled data, we immediately see that $\widehat p = \overline Y$, $\widehat p_L = \overline Y_{1:k}$, and $\widehat p_R = \overline Y_{(k+1):n}$. The result immediately follows from the previous sentence, 
\begin{align*}
    \widehat \Delta_{\mathrm{REG}}(k) 
    &= \sum_{i=1}^{n} \paren{Y_{i} - \overline Y}^2 - \sum_{i=1}^{k} \paren{Y_{i} - \overline Y_{1:k}}^2 - \sum_{i=k+1}^{n} \paren{Y_{i} - \overline Y_{(k+1):n}}^2 \\ 
    &= \sum_{i=1}^{n} \paren{Y_{i}^2 + \overline Y^2 - 2 Y_{i} \overline Y} - \sum_{i=1}^{k} \paren{Y_{i}^2 + \overline Y_{1:k}^2 - 2 Y_{i} \overline Y_{1:k}} \\
    &\hphantom{==} - \sum_{i=k+1}^{n} \paren{Y_{i}^2 + \overline Y_{(k+1):n}^2 - 2 Y_{i} \overline Y_{(k+1):n}} \\ 
    &= \paren{n \widehat p - n \widehat p^{\,2}} - \paren{k \widehat p_L - k \widehat p_L^{\,2}} - \paren{(n-k) \widehat p_R - (n-k) \widehat p_R^{\,2}} \\ 
    &= \frac{n}{2} \paren{2 \widehat p \paren{1 - \widehat p\,} - \frac{k}{n} \cdot 2 \widehat p_L \paren{1 - \widehat p_L} - \frac{n-k}{n} \cdot 2 \widehat p_R \paren{1 - \widehat p_R}} \\ 
    &= \frac{n}{2} \widehat \Delta_{\mathrm{CLS}}(k). 
\end{align*}
Since $n/2$ is strictly positive and independent of $k$, we conclude 
\[ \argmax_{k}\widehat \Delta_{\mathrm{CLS}}(k) = \argmax_{k} \widehat \Delta_{\mathrm{REG}}(k)\]
as required. 

\section{Proofs for \cref{subsec:grad_path}}\label{app:consist-proof}
Under \cref{ass:int_boundary}, the i.i.d.\ feature values are
pairwise distinct almost surely. Consequently, the condition
$X_k<X_{k+1}$ removes no indices from the trimmed grid, and
$\rho_n\le 1/n$ almost surely for all sufficiently large $n$.
We work on this probability-one event throughout the proofs.

\subsection{Proof of \cref{prop:population_grad_deriv}}
For a change fraction $q$, the population child means are given by
\[ \mu_{L, q}\paren{\tau} := \begin{dcases}
    \mu_L & \text{ if } \tau \le q \\ 
    \frac{q \mu_L + (\tau - q) \mu_R}{\tau} & \text{ if } \tau > q \\ 
\end{dcases}\]
and 
\[ \mu_{R, q}\paren{\tau} := \begin{dcases} 
    \frac{(q - \tau) \mu_L + (1 - q) \mu_R}{1-\tau} & \text{ if } \tau < q \\ 
    \mu_R & \text{ if } \tau \ge q. \\
\end{dcases}\]

Since $\tau$ is strictly bounded away from the endpoints by \cref{subsec:theory-setup}, the left and right nodes we consider are nondegenerate. For $\tau \le \tau_{\star}$, we can compute the mean of the children as $\mu_{L, \tau_{\star}}\paren{\tau} = \mu_L$ and 
    \[ \mu_{R, \tau_{\star}}\paren{\tau} = \frac{(\tau_{\star} - \tau) \mu_L + (1 - \tau_{\star}) \mu_R}{1-\tau},\]
    which gives 
    \[ \mu_{L, \tau_{\star}}\paren{\tau} - \mu_{R, \tau_{\star}}\paren{\tau} = -(\mu_R - \mu_L) \frac{1-\tau_{\star}}{1-\tau}.\]
    Plugging this into \eqref{eq:population-gain-fraction},
    \[ G\paren{\tau} = \paren{\mu_R - \mu_L}^2 \frac{\tau (1 - \tau_{\star})^2}{1-\tau}.\]
    If we mirror this derivation for $\tau \ge \tau_{\star}$, we get 
    \[ G\paren{\tau} =  \paren{\mu_R - \mu_L}^2 \frac{(1-\tau) \tau_{\star}^2}{\tau}\]
    as required. 
     We see that at $\tau = \tau_{\star}$, both piecewise functions agree 
    \[ G(\tau_{\star}) = (\mu_R - \mu_L)^2 \tau_{\star} (1-\tau_{\star}),\]
    so $G$ is continuous. Next, differentiating the two branches of $G$ yields 
    \[  G'\paren{\tau} = (\mu_R - \mu_L)^2 \frac{(1 - \tau_{\star})^2}{(1-\tau)^2} > 0\]
    for $\tau < \tau_{\star}$ and 
    \[ G'\paren{\tau} = - (\mu_R - \mu_L)^2 \frac{\tau_{\star}^2}{\tau^2} < 0\]
    for $\tau > \tau_{\star}$. From the signs of $G'\paren{\tau}$, it's clear that $G$ is increasing to the left of $\tau_{\star}$ and decreasing to its right; therefore, $\tau_{\star}$ is the unique maximizer. Now, consider arbitrary $\delta > 0$ satisfying $[\tau_{\star} - \delta, \tau_{\star} + \delta] \subset (\alpha, 1-\alpha)$. The set 
    \[ \set{\tau \in [\alpha, 1-\alpha] : |\tau - \tau_{\star}| \ge \delta} \]
    is compact. Moreover, we know $G'$ is continuous and nonzero (as it doesn't include the unique maximizer $\tau_{\star}$) on the set since its piecewise functions are, so $|G'\paren{\tau}|$ attains a strictly positive minimum and finite maximum. This is exactly the last line of the proposition statement. 

\subsection{Proof of \cref{lma:cart_sep}}
Define $C_n = \sum_{i=1}^{n} \1{X_i \le c_{\star}}$ and $\tau_n = C_n/n$. By the strong law of large numbers, we have $\tau_n \to \tau_{\star}$ almost surely. Under the relabeling convention in \cref{subsec:theory-setup}, we have 
% \[ Y_i = \begin{dcases}
%     \mu_L + \eps_i & \text{ for } i \le C_n \\ 
%     \mu_R + \eps_i & \text{ for } i > C_n. \\
% \end{dcases}\]
\begin{equation}\label{eq:sorted_dgp_reframed}
     Y_i = \mu_L \1{\frac{i}{n} \le \tau_n} + \mu_R \1{\frac{i}{n} > \tau_n} + \eps_i.
\end{equation}
The sorted errors remain i.i.d with mean 0 and finite variance $\sigma^2$ because of \cref{ass:error}. Define $S_j := \sum_{i=1}^{j} \eps_i$. By Kolmogorov's Inequality, 
\[ \Pr{\max_{1 \le j \le n} |S_j| > x\sqrt{n} \middle| X_{1:n}} \le \frac{\Var{S_n \middle| X_{1:n}}}{x^2 n} = \frac{\sigma^2}{x^2}. \]
From this, we deduce $\max_{1 \le j \le n} |S_j| = O_\P\textbf{}(\sqrt n)$. For arbitrary $\tau = k/n \in \mc T_n$, 
\begin{align*}
    \widehat \mu_L\paren{\tau} - \widehat \mu_R\paren{\tau} 
    &= \frac{1}{k} \sum_{i=1}^{k} Y_i - \frac{1}{n-k} \sum_{i = k+1}^{n} Y_i  \\
    % = \frac{1}{k} \sum_{i=1}^{k} \mu_L \1{i \le C_n} + \mu_R \1{i > C_n} - \frac{1}{n-k} \sum_{i=k+1}^{n} \mu_L \1{i \le C_n} + \mu_R \1{i > C_n}  
    &= h\paren{\tau} + \frac{1}{k} \sum_{i=1}^{k} \eps_i - \frac{1}{n-k} \sum_{i=k+1}^{n} \eps_i \\ 
    &= h\paren{\tau} + \frac{S_k}{k} - \frac{S_n - S_k}{n-k},
\end{align*}
where 
\[ h\paren{\tau} := \frac{1}{k} \sum_{i=1}^{k} \left[\mu_L \1{i \le C_n} + \mu_R \1{i > C_n} \right] - \frac{1}{n-k} \sum_{i=k+1}^{n} \left[\mu_L \1{i \le C_n} + \mu_R \1{i > C_n}\right]. \]
Since $\mc T_n$ is restricted to indices of $\mc K_n$ which obey $k \ge \alpha n$ and $\alpha n \le n-k$, our rate from the Kolmogorov inequality can be applied to 
\[ \max_{\tau \in \mc T_n} \abs{\frac{S_k}{k}} \le \frac{\max_{1 \le j \le n} |S_j|}{\alpha n} = O_\P(n^{-1/2})\]
and 
\[ \max_{\tau \in \mc T_n} \abs{\frac{S_n - S_k}{n-k}} \le \frac{2\max_{1 \le j \le n} |S_j|}{\alpha n} = O_\P(n^{-1/2}).\]
From the statement above, 
\[ \max_{\tau \in \mc T_n} \abs{\widehat \mu_L\paren{\tau} - \widehat \mu_R\paren{\tau} - h\paren{\tau}} = \max_{\tau \in \mc T_n} \abs{\frac{S_k}{k} - \frac{S_n-S_k}{n-k}} =  o_\P(1).\]
From the explicit formula for $h\paren{\tau}$, we see that $\abs{h\paren{\tau}} \le \abs{\mu_R - \mu_L}$ uniformly over $\tau \in \mc T_n$. Define $G_{\tau_n}$ to be the general piecewise equation from \cref{prop:population_grad_deriv} but with $\tau_n$ in place of $\tau_{\star}$, i.e. $G := G_{\tau_{\star}}$ for the $G$ in \cref{prop:population_grad_deriv}. As per the decomposition of \eqref{eq:emp-cart-gain}, 
\begin{align*}
    \abs{\widehat G_n\paren{\tau} - G_{\tau_n}\paren{\tau}}
    &= \abs{\tau \paren{1 - \tau} \paren{\widehat \mu_L\paren{\tau} - \widehat \mu_R\paren{\tau}}^2  - \tau ( 1-\tau) h\paren{\tau}^2} \\ 
    &= \tau(1-\tau) \abs{\paren{\widehat \mu_L\paren{\tau} - \widehat \mu_R\paren{\tau} - h\paren{\tau} + h\paren{\tau}}^2 - h\paren{\tau}^2} \\ 
    &= \tau(1-\tau) \abs{2 \paren{\widehat \mu_L\paren{\tau} - \widehat \mu_R\paren{\tau} - h\paren{\tau}} h\paren{\tau} + \paren{\widehat \mu_L\paren{\tau} - \widehat \mu_R\paren{\tau} - h\paren{\tau}}^2} \\ 
    &\le \tau(1-\tau) \bracks{2 \abs{\widehat \mu_L\paren{\tau} - \widehat \mu_R\paren{\tau} - h\paren{\tau}} \abs{h\paren{\tau}} + \abs{\widehat \mu_L\paren{\tau} - \widehat \mu_R\paren{\tau} - h\paren{\tau}}^2} \\ 
    &\le \tau(1-\tau) \bracks{2 \abs{\widehat \mu_L\paren{\tau} - \widehat \mu_R\paren{\tau} - h\paren{\tau}} \abs{\mu_R - \mu_L} + \abs{\widehat \mu_L\paren{\tau} - \widehat \mu_R\paren{\tau} - h\paren{\tau}}^2} \\ 
    &= o_\P(1). 
\end{align*}
Taking maximum over $\tau \in \mc T_n$ gives us the first part 
 \[ \max_{\tau \in \mc T_n} \abs{\widehat G_n\paren{\tau} - G_{\tau_n}\paren{\tau}} \xto{\P} 0\]
 as required. We observe that $(q, \tau) \mapsto G_q(\tau)$ (which we recall from the piecewise breakdown is in terms of both $q$ and $\tau$) is jointly continuous on $(\alpha, 1-\alpha) \times [\alpha, 1-\alpha]$. Since $\tau_n \to \tau_{\star}$ almost surely, $\tau_n$ eventually lies in a fixed compact neighborhood $J\subset(\alpha,1-\alpha)$ of $\tau_{\star}$. Thus, uniform continuity on $J\times[\alpha,1-\alpha]$ gives 
\[ \max_{\tau \in \mc T_n} \abs{G_{\tau_n}\paren{\tau} - G\paren{\tau}} \xto{\P} 0. \]    
We can conclude the first part now via triangle inequality, 
\[ \max_{\tau \in \mc T_n} \abs{\widehat G_n\paren{\tau} - G\paren{\tau}} \le \max_{\tau \in \mc T_n} \abs{\widehat G_n\paren{\tau} - G_{\tau_n}\paren{\tau}} + \max_{\tau \in \mc T_n} \abs{G_{\tau_n}\paren{\tau} - G\paren{\tau}} \xto{\P} 0\]
as required. 

For the second part, fix a $\delta > 0$ satisfying $[\tau_{\star} - \delta, \tau_{\star} + \delta] \subset (\alpha, 1-\alpha)$. By \cref{prop:population_grad_deriv}, the quantity 
\[ \gamma_\delta := G(\tau_{\star}) - \sup_{\substack{v \in [\alpha, 1-\alpha] \\ |v - \tau_{\star}| \ge \delta}} G\paren{v} \] 
is a strictly positive constant that may depend on $\delta$ but is independent of $n$. Moreover, define 
\[ d(\eps) := \sup_{\substack{u \in [\alpha, 1-\alpha] \\ |u - \tau_{\star}| \le \eps}} G(\tau_{\star}) - G(u).\]
By continuity of $G$, we see that $d(\eps) \to 0$ as $\eps \to 0$. As such, we choose a $\widetilde \delta \in (0, \delta)$ such that $d(\widetilde \delta) \le \gamma_\delta/4$. In addition, for sufficiently large $n$, the set $\mc T_n\cap[\tau_{\star}-\widetilde\delta,\tau_{\star}+\widetilde\delta]$ is nonempty since $\rho_n\le 1/n<\widetilde\delta$. On the event $\mc S := \set{\max_{\tau \in \mc T_n} \abs{\widehat G_n\paren{\tau} - G\paren{\tau}} \le \gamma_\delta/8}$, we have 
\begin{align*}
    \min_{\substack{u \in \mc T_n \\ \abs{u - \tau_{\star}} \le \widetilde \delta}} \widehat G_n\paren{u} 
    &= \min_{\substack{u \in \mc T_n \\ \abs{u - \tau_{\star}} \le \widetilde \delta}} G(\tau_{\star}) - \paren{G(\tau_{\star}) - G(u)} - \paren{G(u) - \widehat G_n\paren{u}} \\ 
    &\ge G(\tau_{\star}) - \frac{\gamma_\delta}{4} - \frac{\gamma_\delta}{8}
\end{align*}
and 
\begin{align*}
    \max_{\substack{v \in \mc T_n \\ \abs{v - \tau_{\star}} \ge \delta}} \widehat G_n\paren{v} 
    &= \max_{\substack{v \in \mc T_n \\ \abs{v - \tau_{\star}} \ge \delta}} G(\tau_{\star}) + \paren{G\paren{v} - G(\tau_{\star})} + \paren{\widehat G_n\paren{v} - G\paren{v}} \\ 
    &\le G(\tau_{\star}) - \gamma_\delta + \frac{\gamma_\delta}{8}.
\end{align*}
As a result,
\[ \min_{\substack{u \in \mc T_n \\ |u - \tau_{\star}| \le \widetilde \delta}} \widehat G_n\paren{u} \ge G(\tau_{\star}) - \frac{\gamma_\delta}{4} - \frac{\gamma_\delta}{8} > G(\tau_{\star}) - \gamma_\delta + \frac{\gamma_\delta}{8} \ge \max_{\substack{v \in \mc T_n \\ |v - \tau_{\star}| \ge \delta}} \widehat G_n\paren{v}.\]
Using $\max_{\tau \in \mc T_n} \abs{\widehat G_n\paren{\tau} - G\paren{\tau}} \xto{\P} 0$ from the first part implies $\Pr{\mc S} \to 1$, which shows that our desired inequality for the second part holds as required. 

\subsection{Proof of \cref{lma:grad_consistency}}
We reuse existing notation and derivations from the proof of \cref{lma:cart_sep}. 
% Fix $\delta > 0$ and define $\mc D_\delta := \set{\tau \in \mc T_n : |\tau - \tau_{\star}| \ge \delta}$.  
% From the proof of \cref{lma:cart_sep}, we recall that 
% \[ \max_{\tau \in \mc T_n} \abs{\frac{S_k}{k}} \le \frac{\max_{1 \le j \le n} |S_j|}{\alpha n} = O_\P(n^{-1/2}) = o_\P(1)\]
% and 
% \[ \max_{\tau \in \mc T_n} \abs{\frac{S_n - S_k}{n-k}} \le \frac{2\max_{1 \le j \le n} |S_j|}{\alpha n} = O_\P(n^{-1/2}) = o_\P(1).\]
We recall our local averaging interval and local average
\[ W_n(k) := \set{i : \abs{i - k} \le h_n} \cap \set{1, \ldots, n} \text{ and } \widehat \mu_k\paren{\tau} := \frac{1}{|W_n(k)|} \sum_{i \in W_n(k)} Y_i.\]
Moreover, since $h_n/n \to 0$ and $k \in \mc K_n$ satisfies
$\alpha n \le k \le (1-\alpha)n$, every local averaging interval is
untruncated for sufficiently large $n$. Setting $S_0 := 0$, for such $n$,
\begin{align*}
    \max_{k \in \mc K_n}
    \abs{\frac{1}{|W_n(k)|} \sum_{i \in W_n(k)} \eps_i}
    &= \max_{k \in \mc K_n}
    \abs{\frac{S_{k+h_n} - S_{k-h_n-1}}{2h_n+1}} \\
    &\le \frac{2 \max_{1 \le j \le n} |S_j|}{2h_n+1}
    = O_\P\paren{\frac{\sqrt n}{h_n}} = o_\P(1),
 \end{align*}
where the final equality is from \cref{ass:bandwidth}. 

Fix $\delta > 0$ satisfying
$[\tau_{\star}-\delta,\tau_{\star}+\delta] \subset (\alpha,1-\alpha)$
and define $\mc D_\delta := \set{\tau \in \mc T_n : |\tau - \tau_{\star}| \ge \delta}$.
Since $\tau_n \to \tau_{\star}$ holds almost surely, the event
$\mc S := \set{\abs{\tau_n - \tau_{\star}} < \delta/4}$ obeys
$\Pr{\mc S} \to 1$. 
In addition, \cref{ass:bandwidth} implies that for sufficiently large $n$,
we see $h_n / n < \delta/4$. On $\mc S$, for such $n$, any local
averaging interval whose center satisfies $\tau=k/n \le \tau_{\star}-\delta$
or $\tau=k/n \ge \tau_{\star}+\delta$ lies entirely before or after the random
change index $n\tau_n$, respectively. Thus, 
\[ \widehat \mu_k\paren{\tau} - \paren{\mu_L \1{\tau \le \tau_n} + \mu_R \1{\tau > \tau_n}} = o_\P(1)\]
uniformly over $\mc D_\delta$. 
% From the proof of \cref{lma:cart_sep}, we recall that 
% \[ \max_{\tau \in \mc T_n} \abs{\frac{S_k}{k}} \le \frac{\max_{1 \le j \le n} |S_j|}{\alpha n} = O_\P(n^{-1/2}) = o_\P(1)\]
% and 
% \[ \max_{\tau \in \mc T_n} \abs{\frac{S_n - S_k}{n-k}} \le \frac{2\max_{1 \le j \le n} |S_j|}{\alpha n} = O_\P(n^{-1/2}) = o_\P(1).\]

We recall the population child means $\mu_{L, q}\paren{\tau}$ and $\mu_{R, q}\paren{\tau}$ defined in the proof of \cref{prop:population_grad_deriv}.
Then, by the Kolmogorov bounds in the proof of \cref{lma:cart_sep}, 
\[ \max_{\tau \in \mc D_\delta} \abs{\widehat \mu_L\paren{\tau} - \mu_{L, \tau_n}\paren{\tau}} = \max_{\tau \in \mc D_\delta} \abs{\frac{S_k}{k}} = O_\P(n^{-1/2}) = o_\P(1)\]
and 
\[ \max_{\tau \in \mc D_\delta} \abs{\widehat \mu_R\paren{\tau} - \mu_{R, \tau_n}\paren{\tau}} = \max_{\tau \in \mc D_\delta} \abs{\frac{S_k - S_n}{n-k}} = O_\P(n^{-1/2}) = o_\P(1).\]
In fact, on $\mc S$, we see that each $\tau \in \mc D_\delta$ must either lie to the left of both $\tau_n$ and $\tau_{\star}$ or to the right of both. For $\tau < \tau_n, \tau_{\star}$, we have $\abs{\mu_{L, \tau_n}\paren{\tau} - \mu_{L, \tau_{\star}}\paren{\tau}} = 0$ and 
\begin{align*}
    \abs{\mu_{R, \tau_n}\paren{\tau} - \mu_{R, \tau_{\star}}\paren{\tau}}
    &= \abs{\frac{(\tau_n - \tau) \mu_L + (1 - \tau_n) \mu_R}{1-\tau} - \frac{(\tau_{\star} - \tau) \mu_L + (1 - \tau_{\star}) \mu_R}{1-\tau}} \\ 
    &= \frac{\abs{\mu_R - \mu_L}}{1 - \tau} \abs{\tau_n - \tau_{\star}} \\ 
    &\le \frac{\abs{\mu_R - \mu_L}}{\alpha} \abs{\tau_n - \tau_{\star}},
\end{align*}
where we use $\tau \in [\alpha, 1-\alpha]$. Similarly, for $\tau > \tau_n, \tau_{\star}$, we have $\abs{\mu_{R, \tau_n}\paren{\tau} - \mu_{R, \tau_{\star}}\paren{\tau}} = 0$ and 
\begin{align*}
    \abs{\mu_{L, \tau_n}\paren{\tau} - \mu_{L, \tau_{\star}}\paren{\tau}}
    &= \abs{\frac{\tau_n \mu_L + (\tau - \tau_n) \mu_R}{\tau} - \frac{\tau_{\star} \mu_L + (\tau - \tau_{\star}) \mu_R}{\tau}} \\ 
    &= \frac{\abs{\mu_R - \mu_L}}{\tau} \abs{\tau_n - \tau_{\star}} \\ 
    &\le \frac{\abs{\mu_R - \mu_L}}{\alpha} \abs{\tau_n - \tau_{\star}}.
\end{align*}
Since $\tau_n \to \tau_{\star}$ almost surely, we have 
\[ \max_{\tau \in \mc D_\delta} \abs{\mu_{L, \tau_n}\paren{\tau} - \mu_{L, \tau_{\star}}\paren{\tau}} = o_\P(1) \text { and } \max_{\tau \in \mc D_\delta} \abs{\mu_{R, \tau_n}\paren{\tau} - \mu_{R, \tau_{\star}}\paren{\tau}} = o_\P(1).\]

Finally, we can see that in either case $\tau < \tau_n, \tau_{\star}$ or $\tau > \tau_n, \tau_{\star}$, we have 
\[ \paren{\mu_L \1{\tau \le \tau_n} + \mu_R \1{\tau > \tau_n}} - \paren{\mu_L \1{\tau \le \tau_{\star}} + \mu_R \1{\tau > \tau_{\star}}} = 0.\]

Thus, our three empirical quantities that make up $\widehat g_n\paren{\tau}$, i.e. $\widehat \mu_k$, $\widehat \mu_L$, and $\widehat \mu_R$, all converge uniformly on $\mc D_\delta$ to their corresponding $\tau_{\star}$ population counterparts. It remains to now show that the product of these terms still maintains uniform convergence; this cleanup is immediate from a Lipschitz continuity argument. For the mapping 
\[ \Phi(x,y,z) := -(x-y)(2z-x-y),\]
we compute its gradient 
\[ \nabla \Phi(x,y,z) = -2(z-x, y-z, x-y).\]
All three population means are bounded in absolute value by
$\max\set{|\mu_R|,|\mu_L|}$. The empirical means converging uniformly
to the population means implies that, with probability tending to 1,
all three empirical means are bounded in absolute value by
$\max\set{|\mu_R|,|\mu_L|}+1$, uniformly over $\mc D_\delta$.
On this event, every point $(x,y,z)$ on a line segment joining an
empirical triple to its population counterpart satisfies
\[ \norm{\nabla \Phi(x,y,z)}_\infty \le 4 \paren{\max\set{|\mu_R|, |\mu_L|} + 1} =: L. \]
Using \eqref{eq:emp-grad-theory} and the identity
\[
g\paren{\tau}
=
\Phi\paren{
    \mu_{L,\tau_{\star}}\paren{\tau},
    \mu_{R,\tau_{\star}}\paren{\tau},
    \mu_L \1{\tau \le \tau_{\star}} + \mu_R \1{\tau > \tau_{\star}}
}
\]
for $\tau \in \mc D_\delta$, the mean value theorem gives, on this event,
\begin{align*}
    \max_{\tau \in \mc D_\delta} \abs{\widehat g_n\paren{\tau} - g\paren{\tau}} 
    &\le L \max_{\tau \in \mc D_\delta} \left( \abs{\widehat \mu_L\paren{\tau} - \mu_{L, \tau_{\star}}\paren{\tau}} + \abs{\widehat \mu_R\paren{\tau} - \mu_{R, \tau_{\star}}\paren{\tau}} \right. \\
    &\hphantom{===} + \left. \abs{\widehat \mu_k\paren{\tau} - \paren{\mu_L \1{\tau \le \tau_{\star}} + \mu_R \1{\tau > \tau_{\star}}}} \right) \\ 
    &= o_\P(1).
\end{align*}
Since this event has probability tending to 1, this proves the first
part of the lemma.

For the second part of the lemma statement, define 
\[ c := \frac12 \inf_{\substack{ \tau \in [\alpha, 1-\alpha] \\ |\tau - \tau_{\star}| \ge \delta } } |g\paren{\tau}| \quad \text{ and } \quad b := \sup_{\substack{ \tau \in [\alpha, 1-\alpha] \\ |\tau - \tau_{\star}| \ge \delta } } |g\paren{\tau}|.\]
These constants may depend on $\delta$ but are independent of $n$.
From \cref{prop:population_grad_deriv},
$0<c \le b<\infty$,
$g\paren{\tau} \le -2c$ for $\tau \le \tau_{\star} - \delta$
(where $g$ is negative), and
$g\paren{\tau} \ge 2c$ for $\tau \ge \tau_{\star} + \delta$
(where $g$ is positive).
Uniform convergence from the first part implies that the event
\[
\set{
    \max_{\tau \in \mc D_\delta}
    \abs{\widehat g_n\paren{\tau}-g\paren{\tau}} \le c
}
\]
has probability tending to 1. On this event, for $\tau \in \mc T_n$,
we have $\widehat g_n\paren{\tau} \le -c$ when
$\tau \le \tau_{\star}-\delta$ and $\widehat g_n\paren{\tau} \ge c$
when $\tau \ge \tau_{\star}+\delta$.
Finally, on the same event,
\[ \max_{\tau \in \mc D_\delta} \abs{\widehat g_n\paren{\tau}} \le \max_{\tau \in \mc D_\delta} \abs{\widehat g_n\paren{\tau} - g\paren{\tau}} + \max_{\tau \in \mc D_\delta} \abs{g\paren{\tau}} \le b + b = 2b, \]
where the last inequality uses $c \le b$.

\begin{remark*}
    The constant 2 in $2 b$ is by no means tight.
    This bound would hold with $(1+\eps)b$ for any fixed
    $\eps > 0$, with probability tending to 1.
\end{remark*}

\subsection{Proof of \cref{lma:path_entry}}
For fixed $\delta > 0$ satisfying $[\tau_{\star} - \delta, \tau_{\star} + \delta] \subset (\alpha, 1-\alpha)$, by \cref{lma:grad_consistency}, there exists an event $\mc S$, with $\Pr{\mc S} \to 1$, in which 
$\widehat g_n\paren{\tau} \le -c$ for $\tau \le \tau_{\star} - \delta$, $\widehat g_n\paren{\tau} \ge c$ for $\tau \ge \tau_{\star} + \delta$, and $\abs{\widehat g_n\paren{\tau}} \le 2 b$ for all $\tau$ such that $|\tau - \tau_{\star}| \ge \delta$. 
Since $c > 0$, by looking at the sign of the gradient on $\mc S$, we see that if $\widehat \tau_t < \tau_{\star} - \delta$, the unprojected gradient update moves right; likewise, if $\widehat \tau_t > \tau_{\star} + \delta$, the unprojected gradient update moves left. We work on $\mc S$ for the remainder of the proof. 

Denote the interval $I_\delta := [\tau_{\star} - \delta, \tau_{\star} + \delta]$. Since the step size $\eta_n \to 0$ and $\widehat g_n\paren{\tau}$ is uniformly bounded for $\tau \not \in I_\delta$, we can see that for sufficiently large $n$ the unprojected update step remains in $[\alpha, 1-\alpha]$. Moreover, it's clear by definition that projection can only move the update step by at most $\rho_n$. 

% We define the guaranteed amount of progress for iteration towards the true changepoint when outside $I_\delta$ by 
% \[ D = \eta_n \cdot \frac{c_\delta}{2} - \rho_n.\]
% Then by \cref{ass:schedule}, 
% \[ \frac{D}{\eta_n} = \frac{c_\delta}{2} - \frac{\rho_n}{\eta_n} \longto{} \frac{c_\delta}{2}.\]
Suppose some timestep $t$ is such that $\widehat \tau_t$ is to the left of $I_\delta$ and the next update $\widehat \tau_{t+1}$ has not entered $I_\delta$. Then, 
\[ \widehat \tau_{t+1} - \widehat \tau_t \ge -\eta_n \widehat g_n\paren{\widehat \tau_t} - \rho_n \ge \eta_n \cdot \frac{c}{2} - \rho_n =: L \] 
by the schedule in \cref{ass:schedule}. We conceptually view $L$ as the lower bound on progress for a single iteration towards the true change point when outside $I_\delta$. By \cref{ass:schedule} we have $L/\eta_n \to c/2 > 0$ so $L > 0$ eventually; this strict positivity is vital in ensuring that future iterations actually make progress. Similarly, it's easy to see if $\widehat \tau_t$ was to the right of $I_\delta$ and the update $\widehat \tau_{t+1}$ did not enter $I_\delta$, then 
\[ \widehat \tau_t - \widehat \tau_{t+1} \ge L\]
using the $\widehat g_n\paren{\tau} \ge c$ for $\tau$ to the right of $I_\delta$. 

Naturally, we want to find an upper bound $U$ on these updates. We see 
\[ \abs{\widehat \tau_{t+1} - \widehat \tau_t} \le \eta_n \abs{\widehat g_n\paren{\widehat \tau_t}} + \rho_n \le 2 \eta_n b + \rho_n := U \to 0\]
since $\eta_n \to 0$ by \cref{ass:schedule} and $\rho_n \to 0$ since $\rho_n / \eta_n \to 0$ by construction. This is pivotal because $U \to 0$ means that for sufficiently large $n$, $U < 2\delta$, and thus, $\widehat \tau_{t+1}$ can never cross from one side of $I_\delta$ to the other without landing in $I_\delta$. 

Suppose for the sake of contradiction that the initial starting point $\widehat \tau_0 < \tau_{\star} - \delta$ and the gradient descent never enters $I_\delta$. Then, every iterate remains to the left of $I_\delta$ and so after $T_n$ timesteps, 
\[ \widehat \tau_{T_n} \ge \widehat \tau_{T_n - 1} + L \ge \cdots \ge \widehat \tau_0 + T_n L. \]
However, 
\[ T_n L = T_n \paren{\eta_n \cdot \frac{c}{2} - \rho_n} = T_n \eta_n \paren{\frac{c}{2} - \frac{\rho_n}{\eta_n}} \to \infty \]
by \cref{ass:schedule}. This would imply that $\widehat \tau_{T_n}$ would eventually exceed $1 - \alpha$ which clearly contradicts $\mc T_n \subseteq [\alpha, 1-\alpha]$. The derivation can be easily mirrored for $\widehat \tau_0 > \tau_{\star} + \delta$. Thus, either the gradient descent must start at or eventually enter $I_\delta$. This immediately implies 
\[ \min_{0 \le t \le T_n} \abs{\widehat \tau_t - \tau_{\star}} \le \delta, \] 
and since we're working on $\mc S$, 
\[ \Pr{\min_{0 \le t \le T_n} \abs{\widehat \tau_t - \tau_{\star}} \le \delta} \ge \Pr{\mc S} \to 1\]
as required.

\end{document}